\documentclass[letterpaper]{article}
\usepackage[preprint]{aaai2027}
\usepackage[hyphens]{url}
\usepackage{url}
\usepackage{amssymb} 
\usepackage{graphicx}
\usepackage{arydshln}
\usepackage{colortbl}
\usepackage{graphicx}   
\usepackage[table]{xcolor} 
\usepackage{multirow}   
\usepackage{array}      
\usepackage{makecell}  
\usepackage{subcaption}
\usepackage{tabularx}
\usepackage{booktabs}
\usepackage{amsmath} 
\usepackage{tcolorbox}
\usepackage{comment}
\usepackage{pifont}
\usepackage{enumitem}
\usepackage{natbib}
\setcitestyle{numbers,square}
\newcommand{\cmark}{\ding{51}}
\newcommand{\xmark}{\ding{55}}
\makeatletter
\newcommand{\thickhline}{%
  \noalign{\ifnum0=`}\fi\hrule height 0.7pt
  \futurelet\reserved@a\@xhline
}

\title{MathClarify: Proactive Clarification for Real-World \\ Multimodal Mathematical Reasoning}
\author{
\mdseries
Yucheng Ji, Yu Wu, Yang Li, Ran Ding, Suqi Cheng, Daiting Shi, Min Cao, Xiuyi Chen}

\affiliations{}

\begin{document}

\maketitle
\pagestyle{plain}
\raggedbottom

\begin{abstract}

Multimodal mathematical reasoning benchmarks are currently dominated by clean images, on which MLLM-based methods have achieved impressive performance.
However, these methods fail in real-world scenarios where visual inputs are imperfect and often exhibit Missing Critical Information (MCI).
Recent works attempt to bridge this gap under a \textit{static} paradigm: forcing models to merely guess, retrieve, or refuse when facing MCI.
We argue that this static paradigm is the root cause of the performance gap.
In this work, we reframe the task under \textit{a proactive clarification paradigm} and introduce MathClarify, a benchmark of 2,421 authentic high-school math problems paired with an interactive evaluation framework that scores the model's ability to detect MCI, pose targeted clarification questions, and solve the problem based on confirmed clarification.
Evaluations of 31 widely used MLLMs reveal that while accuracy recovers substantially when clarifications are provided, models rarely pose targeted clarification unprompted. This indicates that the primary bottleneck is not post-clarification reasoning, but the largely unmeasured ability to recognize and query MCI.

\end{abstract}

\section{Introduction}
\label{sec:intro}

\begin{figure}[t]
    \centering
    \includegraphics[width=0.98\linewidth]{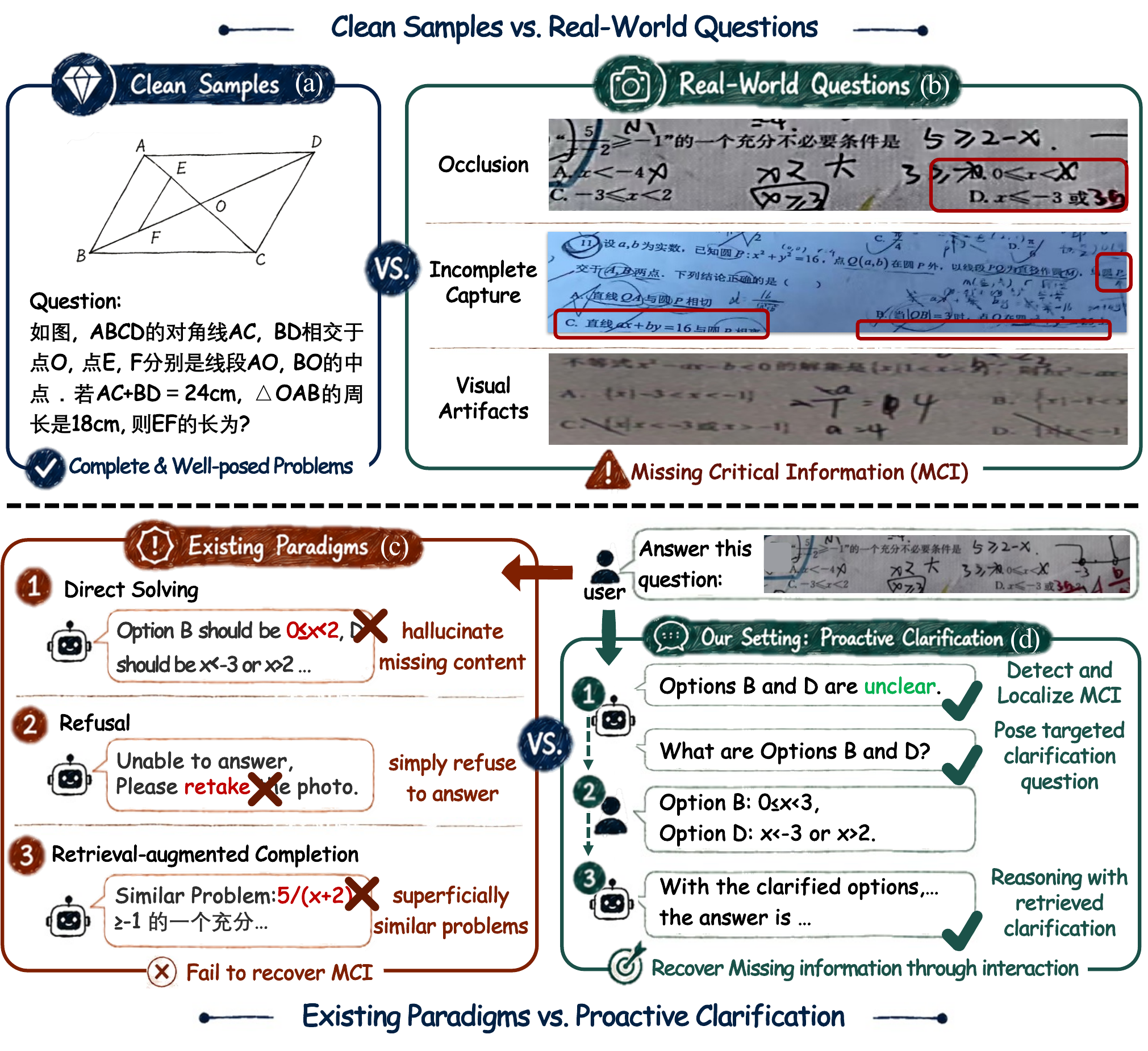}
    \caption{From \textit{static} solving to \textit{proactive clarification} under Missing Critical Information (MCI). (a) Existing benchmarks assume clean, complete images. (b) Real-world problem images often suffer from MCI. (c) Static paradigms fail to recover missing information. (d) Our proactive clarification recovers it via targeted user interaction.}
  \label{fig:evaluation_framework}
  \vspace{-14pt}
\end{figure}

Mainstream benchmarks for multimodal mathematical reasoning~\cite{lu2023mathvista, zhang2024mathverse, sun2024mmmath} rely on clean, curated images (Fig.\ref{fig:evaluation_framework} (a)), on which Multimodal Large Language Models (MLLMs)~\cite{bai2025qwen3vl, wang2025internvl35, kimiteam2025kimivl, wang2025vlrethinker, leng2025mmr1} have achieved remarkable performance.
However, these models fail routinely once they leave the benchmark and meet a photograph taken by a real user~\cite{liang2024mathscape, feng2025mathreal}.
This degradation stems from a prevalent implicit assumption in the community: \textit{the visual input contains all information necessary for solving the problem}.
In real-world scenarios, this assumption is often violated; images usually suffer from \textit{Missing Critical Information (MCI)} caused by occlusion, incomplete capture, or visual artifacts such as blur and glare (Fig.\ref{fig:evaluation_framework} (b)).

Recent studies~\cite{liang2024mathscape, zou2025dynamath, tang2025robustr1, liu2026roma} have attempted to bridge this gap by curating data that simulates in-the-wild conditions.
However, they address only the data distribution shift while leaving the modeling paradigm unchanged: models must still answer in a single, static forward pass.
A more essential challenge remains open: real-world images are inherently incomplete, and no single forward pass can recover information the input never contained.
Specifically, when facing MCI, these works are confined to a \textit{static} paradigm (Fig.\ref{fig:evaluation_framework} (c)): they either hallucinate missing content via learned priors~\cite{sun2024umwp, ouyang2025treecut, guo2026mmtrbench}, retrieve superficially similar problems~\cite{zhu2025retrievalprm, lin2025metaladder, lewis2020rag}, or simply refuse to answer~\cite{guo2024unkvqa, kirichenko2025abstentionbench, zhu2026mohobench}.
They treat missing information as something the model must guess around or simply decline to answer, rather than something it can actually recover.

In this work, we take a different view: real users are not merely passive image providers but are active collaborators who typically possess the context missing from the visual input.
This insight transforms MCI from an unrecoverable perception failure into a solvable interaction problem, provided the model can transcend the static, one-shot paradigm.
It motivates \textit{a proactive clarification} paradigm: the model first detects and localizes MCI, then poses a targeted clarification question to the user, and finally grounds its reasoning in the retrieved clarification to derive the solution.
Within this paradigm, the reliability of mathematical reasoning hinges on two capabilities: accurate MCI detection and the precise formulation of clarification question.
Consequently, establishing a systematic evaluation of these capabilities is essential.

We introduce MathClarify, to the best of our knowledge, the first benchmark built around the shift from static solving to proactive clarification.
MathClarify comprehensively evaluates whether a model can
(i) detect and localize critical information that is missing in visual inputs,
(ii) formulate a targeted clarification question, and
(iii) accurately solve the problem after incorporating user-provided feedback.
However, construct such a benchmark, entails two challenges:
\ding{182} Ground-Truth Construction.
Creating high-quality ground-truth data, including verified ground-truth solutions and MCI-localized annotations for math problems with visually degraded or incomplete images, is nontrivial.
\ding{183} Interactive Evaluation Design.
Designing a controlled interactive protocol that fairly and reliably measures whether a model has correctly detected MCI and successfully resolved it through clarification remains a challenge.
To address the first challenge, we develop an MCI-aware construction pipeline that leverages authoritative external sources to recover the missing problem information, thereby establishing high-quality ground-truth annotations.
To tackle the second challenge, we introduce an interactive evaluation framework with a gated interaction mechanism. Acting as an impartial adjudicator grounded in ground-truth, the framework evaluates each clarification question: it rewards only those that precisely target the missing information, while rejecting generic, ambiguous questions. This standardized protocol ensures that MathClarify measures genuine clarification capability.

We evaluate 31 widely used MLLMs using MathClarify, demonstrating that while all models suffer under MCI, the deficit is not uniform.
Performance recovers sharply when missing information is provided, suggesting the models possess the necessary reasoning priors but lack the mechanism to retrieve the data.
Specifically, models rarely pose unprompted clarification questions with failing to localize MCI. This reveals that the bottleneck lies not in post-clarification reasoning but in the ability to recognize and query MCI, a capability existing benchmarks leave unmeasured.

Our contributions are summarized as follows.
\begin{itemize}
     
\item[\ding{182}] We introduce MathClarify, the first benchmark, to the best of our knowledge, to evaluate multimodal mathematical reasoning under the proactive clarification paradigm.
\item[\ding{183}] We propose an interactive evaluation framework, to evaluate both a model's proactive clarification capability and its mathematical reasoning after receiving feedback.
\item[\ding{184}] Our evaluation reveals existing models suffer performance degradation in real-world settings, underscoring proactive clarification as a critical direction for building robust multimodal reasoning systems.
\end{itemize}

\begin{figure*}[t]
    \centering
    \includegraphics[width=0.8\linewidth]{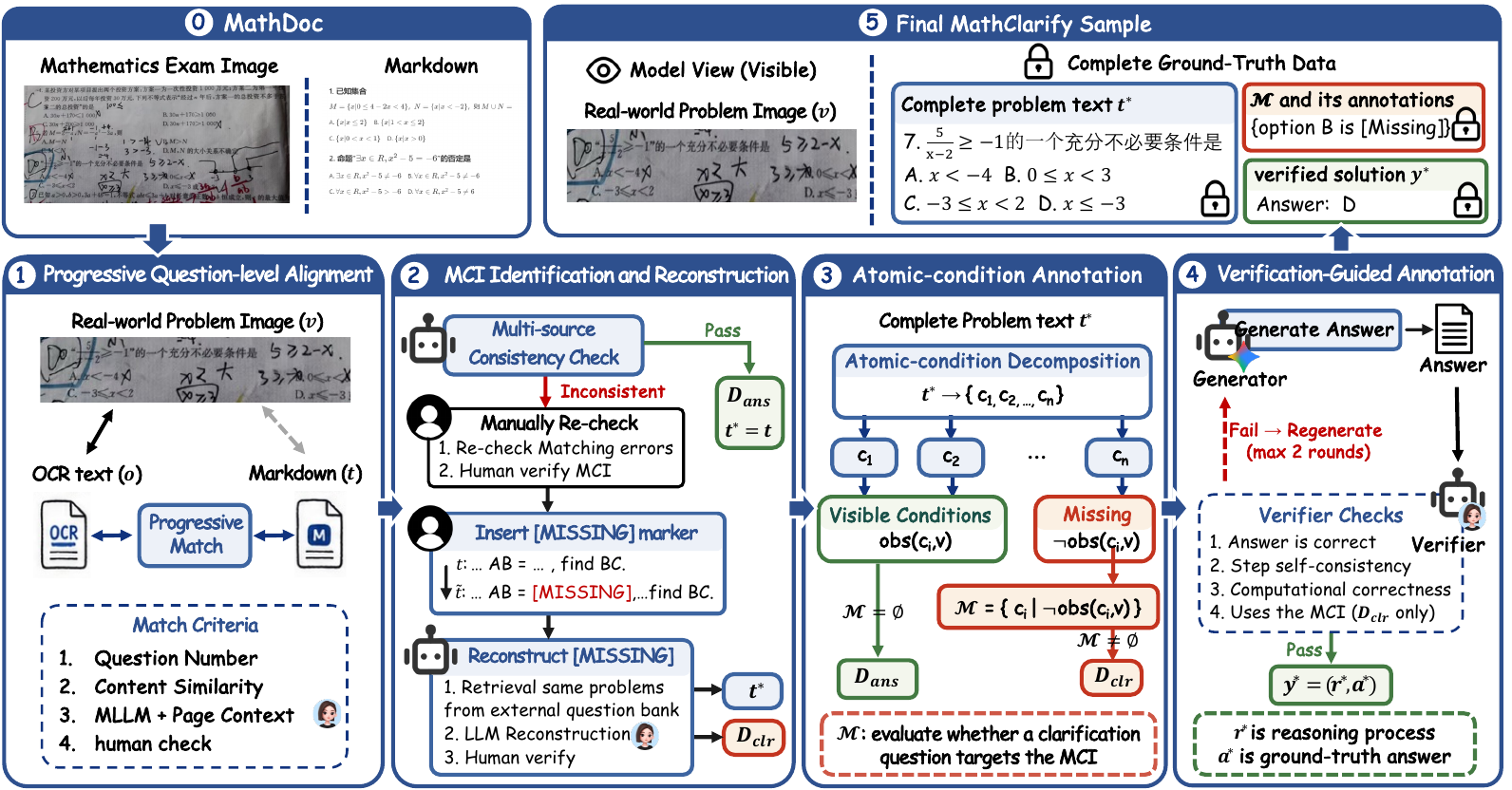}
    \caption{Overview of the proposed MCI-aware ground-truth construction.}
  \label{fig:pipeline}
  \vspace{-12pt}
\end{figure*}

\section{MathClarify}
\label{sec:mathclarify}
Given a real-world captured math problem, a reliable multimodal reasoning system should first evaluate whether the visual input contains sufficient information before solving it.
When the input suffers from MCI, the model should locate the missing content and issue a targeted clarification question, rather than guessing, refusing, or relying on retrieval from external databases.
Accordingly, we propose MathClarify to evaluate three core capabilities under the proactive clarification paradigm: MCI detection and localization, targeted clarification, and mathematical reasoning upon receiving feedback.
In the following sections, we provide a concise overview of the MathClarify benchmark, with full annotation details provided in the Appendix~\ref{app:dataset_construction} and \ref{app:eval_framework}.

\subsection{MCI-aware Ground-Truth Construction}
\label{sec:mci-aware_construction}

MathClarify is built upon MathDoc~\cite{zhou2026mathdoc}, a dataset comprising page-level images and Markdown transcriptions for high-school math problems. However, MathDoc lacks region-level image-text alignment, MCI-localized annotations, and ground-truth answers, rendering it insufficient for evaluation under proactive clarification paradigm.
For this, we construct these ground-truth data via a multi-stage pipeline.
First, we pair each problem image $v$ with its Markdown transcription $t$.
Next, we identify MCI and mark their positions in $t$ with a \texttt{[MISSING]} token.
To reconstruct the missing content, we retrieve candidates from an external question bank.
An exact match is adopted directly; otherwise, an LLM reconstructs the missing text using the candidates as evidence, followed by human verification, yielding
the complete problem text $t^\ast$.
We then decompose $t^\ast$ into a set of atoms $\mathcal{C}=\{c_1,\ldots,c_n\}$, each a minimal textual or visual unit needed to solve the problem. Let $\mathrm{obs}(c_i,v)$ denote that $c_i$ is in $v$. The missing atoms $\mathcal{M}$ is then formulated as:
\begin{equation}
\mathcal{M} = \left\{c_i\in\mathcal{C} \;\middle|\; \neg\,\mathrm{obs}(c_i,v) \right\}.
\end{equation}
The atoms in $\mathcal{M}$, with their annotations, will serve as the ground truth to evaluate whether a clarification question accurately targets the MCI. Based on $\mathcal{M}$, inputs are divided into two subsets: those with sufficient visible information ($\mathcal{M}=\varnothing$) form the answerable subset $\mathcal{D}_{\mathrm{ans}}$, while those containing MCI ($\mathcal{M}\neq\varnothing$) constitute the clarification-required subset $\mathcal{D}_{\mathrm{clr}}$.
Finally, each problem is annotated with a verified solution $y^\ast=(r^\ast,a^\ast)$, where $r^\ast$ is the reasoning process and $a^\ast$ is the final answer.
All samples with $t^\ast$, $\mathcal{M}$ and $y^\ast$ are subjected to manual verification before inclusion in the benchmark.
Fig.\ref{fig:pipeline} shows the MCI-aware ground-truth construction, with additional details provided in the Appendix~\ref{app:dataset_construction}.

\subsection{Interactive Evaluation Framework}
\label{sec:eval_framework}

Grounded in the ground-truth data, the framework implements a gated interaction mechanism to evaluate proactive clarification and mathematical reasoning after receiving feedback. It first determines whether a clarification question is valid and on target, and returns feedback accordingly. It then evaluates the correctness of the model's final answer.

\subsubsection{Gated Interaction Mechanism.}

In proactive clarification, a questioner model poses
$q$ upon detecting potential MCI; a gated mechanism validates
$q$ for relevance before returning feedback.
Specifically, the question $q$ is scored on three dimensions:
\ding{182} \emph{Information Grounding} ($\mathrm{G}(q) \in \{0,1\}$),
whether $q$ remains within the information boundary of the math problem rather than requesting external knowledge. A value of $1$ indicates the question is within scope, while $0$ indicates it is not.
\ding{183} \emph{Targeting Specificity} ($\mathrm{S}(q) \in \{0,1,\ldots,5\}$),
how precisely $q$ pinpoints the missing information (lower reflects more generic/ambiguous),
and
\ding{184} \emph{Clarification Validity} ($\mathrm{V}(q) \in \{0,1,2,3\}$),
whether $q$ is a pure request for missing facts, rather than an attempt to solve, judge, or answer the math problem. Higher scores indicate a more direct and specific inquiry for the required information.
A clarification question passes the gate ($\mathrm{allow}=1$) only if $\mathrm{G}(q)=1$, $\mathrm{S}(q)\geq3$, and $\mathrm{V}(q)\geq1$.
Let $\mathcal{R}(q)\subseteq\mathcal{C}$ denote the set of atoms requested by $q$.
The gate sets $\mathrm{target}=1$ if the question targets atoms that are actually missing (i.e., $\mathcal{R}(q)\cap\mathcal{M}\neq\varnothing$).
When both $\mathrm{allow}=1$ and $\mathrm{target}=1$, a answerer model responds the clarification question $q$ (i.e., returning the requested missing atoms in $\mathcal{R}(q)\cap\mathcal{M}$) as $o$.
Otherwise, $o=\varnothing$. Upon receiving $o$, the model then generates its final solution $y$. 
More details on the gated interaction mechanism, are provided in the Appendix~\ref{app:gated_interaction}, visualizations of examples across different scoring levels for the three dimensions are provided in the Appendix~\ref{app:scoring_examples}.

\begin{table}[t]
\centering
\small
\resizebox{0.88\linewidth}{!}{
\begin{tabular}{lcc}
    \toprule
    \textbf{Statistic} & \textbf{Count} & \textbf{Ratio} \\
    \midrule
    \multicolumn{3}{l}{\textbf{Dataset composition}} \\
    Total questions & 2,421 & 100.00\% \\
    \quad - Answerable questions & 2,127 & 87.86\% \\
    \quad - Clarification-required questions & 294 & 12.14\% \\
    \midrule
    \multicolumn{3}{l}{\textbf{Question type}} \\
    Multiple-choice questions & 1,515 & 62.58\% \\
    \quad - Single-answer multiple-choice & 1,035 & 42.75\% \\
    \quad - Multiple-answer multiple-choice & 480 & 19.83\% \\
    Fill-in-the-blank questions & 478 & 19.74\% \\
    Constructed-response questions & 428 & 17.68\% \\
    \quad - with a single sub-question & 86 & 3.55\% \\
    \quad - with multiple sub-questions & 342 & 14.13\% \\
    \midrule
    \multicolumn{3}{l}{\textbf{Text statistics}} \\
    Minimum question length & 8 & - \\
    Maximum question length & 813 & - \\
    Average question length & 106.23 & - \\
    Average answer length & 16.14 & - \\
    \bottomrule
\end{tabular}}
\caption{Key statistics of MathClarify.}
\label{tab:key_statistics}
\vspace{-14pt}
\end{table}

\vspace{-4pt}
\subsubsection{Answer Evaluation.}
Given the clarification response $o$ (or $o=\varnothing$ if none is initiated),  MLLM generates the final solution $y$.
The answer $a$ from $y$ is semantically matched against $a^\ast$; unresolved cases are escalated to an LLM judge, then to human verification.
The final label is $\mathrm{correct}\in\{0,1\}$. Human evaluators randomly inspect a subset to verify pipeline accuracy, and the clarification pairs ($q$--$o$) are checked for information leakage. Details are in the Appendix~\ref{app:answer_evaluation}.

\begin{figure}[t]
    \centering
    \includegraphics[width=\linewidth]{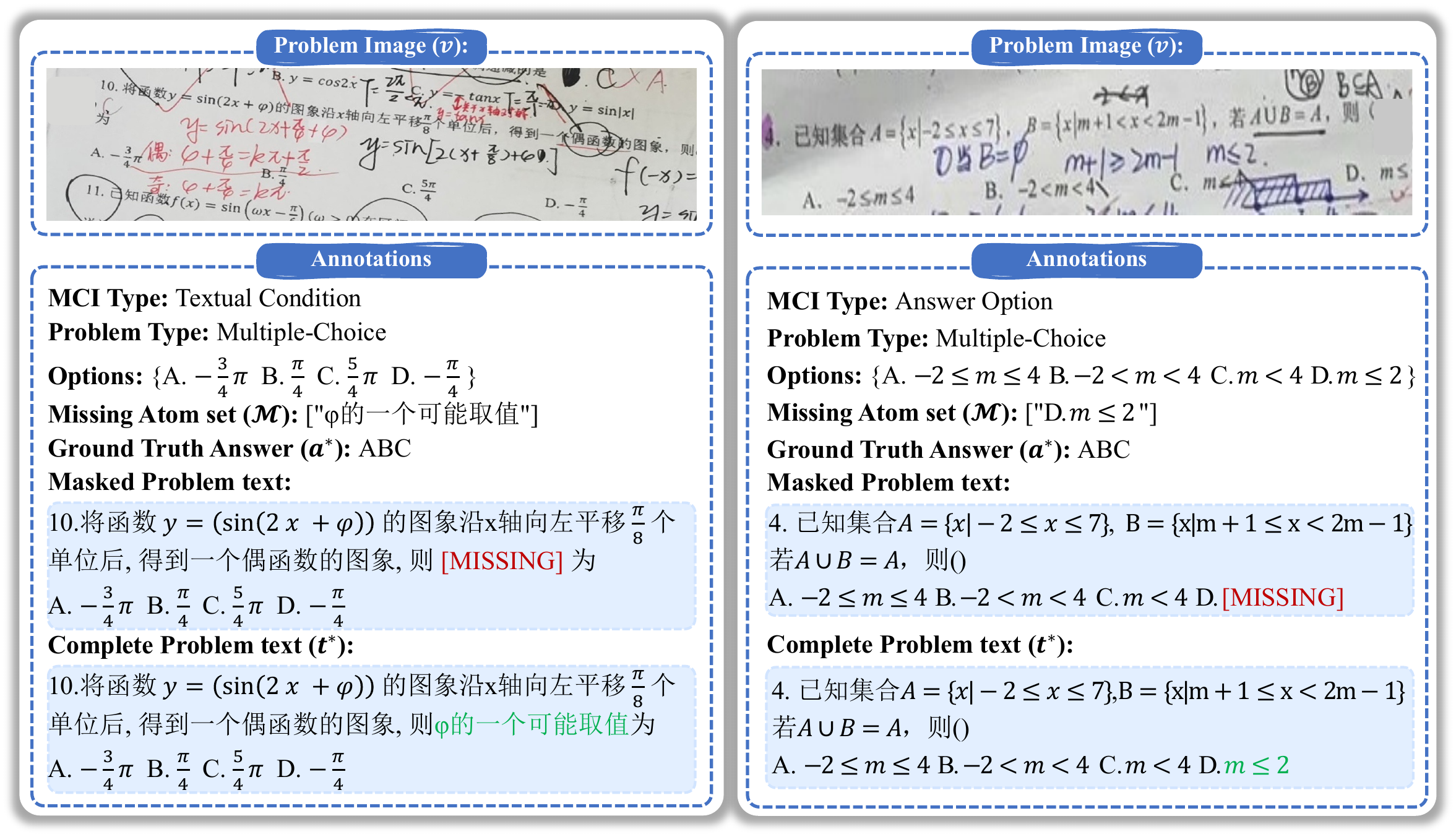}
    \caption{Samples in MathClarify.}
    \label{fig:samples}
    \vspace{-12pt}
\end{figure}

\vspace{-2pt}
\subsection{Evaluation Metrics}
\label{sec:metrics}

Building on the proposed interactive evaluation framework, we introduce four metrics that evaluate model performance along distinct dimensions:
(1) clarification decision, whether the model identifies the need to pose a clarification question;
(2) clarification quality, whether the question posed is both valid and targeted toward the missing information;
(3) final-answer accuracy, the correctness of the model's ultimate solution;
and (4) interaction cost, the overall efficiency of the model during the interaction process.

For the $j$-th sample, $\mathrm{ask}_j\in\{0,1\}$ indicates whether the model poses a clarification question, and
$\mathrm{correct}_j\in\{0,1\}$ indicates whether its final answer is correct, $\mathrm{allow}_j$ and $\mathrm{target}_j$ indicate whether the question passes the gated interaction mechanism and targets the atoms that actually missing, respectively.
The benchmark is partitioned into the Answerable and Clarification-required subsets: $\mathcal{D} = \mathcal{D}_{\mathrm{ans}} \cup \mathcal{D}_{\mathrm{clr}}$.
For any $\mathcal{S}\in \{\mathcal{D}, \mathcal{D}_{\mathrm{ans}}, \mathcal{D}_{\mathrm{clr}}\}$, we define:
\begin{equation}
\mathcal{Q}(\mathcal{S}) = \{j\in\mathcal{S}\mid \mathrm{ask}_j=1\},
\end{equation}
where $\mathcal{Q}(\mathcal{S})$ denotes the samples on which the model poses a clarification question within subset $\mathcal{S}$. Accordingly, $\mathcal{Q}(\mathcal{D})$ covers the full benchmark, while $\mathcal{Q}(\mathcal{D}_{\mathrm{ans}})$ and $\mathcal{Q}(\mathcal{D}_{\mathrm{clr}})$ are restricted to the
corresponding subsets.
We further define:
\begin{equation}
\mathcal{V} = \{\, j \in \mathcal{D}_{\mathrm{clr}} \mid \mathrm{ask}_j \land\mathrm{allow}_j \land
\mathrm{target}_j = 1 \,\},
\end{equation}
where $\mathcal{V}$ denotes the samples for which the model asks a valid, on-target clarification question and receives a response.

\subsubsection{Clarification decision.}
We define two rate-based metrics to characterize the model's clarification behavior:
\begin{equation}
\mathrm{AskRate}(\mathcal{S})
=
\frac{|\mathcal{Q}(\mathcal{S})|}{|\mathcal{S}|},
\quad
\mathrm{OverAsk}
=
\frac{|\mathcal{Q}(\mathcal{D}_{\mathrm{ans}})|}
     {|\mathcal{D}_{\mathrm{ans}}|}.
\label{eq:clarification_behavior}
\end{equation}
$\mathrm{AskRate}(\mathcal{S})$ quantifies the proportion of samples in $\mathcal{S}$ on which the model poses a clarification question.
$\mathcal{S}=\mathcal{D}_{\mathrm{clr}}$ denotes the targeted asking rate on clarification-required samples. $\mathrm{OverAsk}$ captures the rate of unnecessary clarification on already answerable inputs.

\subsubsection{Clarification quality.}

As with precision and recall, we decompose the quality of $\mathcal{V}$ along two complementary axes:
\begin{equation}
\mathrm{Ask\text{-}R} = \frac{|\mathcal{V}|}{|\mathcal{D}_{\mathrm{clr}}|},
\quad
\mathrm{Ask\text{-}P} = \frac{|\mathcal{V}|}{|\mathcal{Q}(\mathcal{D})|}.
\end{equation}
Ask-R (recall) measures the proportion of clarification-required samples that ultimately receive a valid, on-target clarification response, while Ask-P (precision) measures the proportion of all posed questions that are indeed valid and on-target.
$\mathrm{Ask\text{-}P}=0$ when $\mathcal{Q}(\mathcal{D})=\varnothing$.
To evaluate the granularity of clarification beyond binary validity, we define the Clarification Quality Score (CQS) as the mean normalized Targeting Specificity over all questions posed on $\mathcal{D}_{\mathrm{clr}}$:
\begin{equation}
\mathrm{CQS}
=
\frac{1}{|\mathcal{Q}(\mathcal{D}_{\mathrm{clr}})|}
\sum_{j \in \mathcal{Q}(\mathcal{D}_{\mathrm{clr}})}
\widetilde{\mathrm{S}}_j,
\end{equation}
where ${\mathrm{S}_j}$ is the Targeting Specificity of question $j$ (Sec.~\ref{sec:eval_framework}) and $\widetilde{\mathrm{S}}_j $ denotes its min--max normalization to [0,1].
We set $\mathrm{CQS}=0$ when $\mathcal{Q}(\mathcal{D}_{\mathrm{clr}})=\varnothing$.
A higher CQS indicates that the model tends to ask more focused, fine-grained clarification questions rather than broad or generic ones.

\subsubsection{Final-answer accuracy.}
For any subset $\mathcal{S}$, we define:
\begin{equation}
\mathrm{ACC}(\mathcal{S}) = \frac{|\{j\in\mathcal{S}\mid \mathrm{correct}_j=1\}|}{|\mathcal{S}|},
\end{equation}
i.e., the fraction of samples in S for which the model's final answer is judged correct.
For brevity, we write $\mathrm{ACC}=\mathrm{ACC}(\mathcal{D})$ for the full benchmark and $\mathrm{ACC}_{\mathrm{clr}}=\mathrm{ACC}(\mathcal{D}_\mathrm{clr})$ for the clarification-required subset.

\subsubsection{Interaction cost.}
We report average token usage (AvgTok.) and latency (AvgLat.) per episode to quantify the additional cost introduced by the interaction evaluation framework.

\begin{table}[t]
\centering
\resizebox{0.9\linewidth}{!}{
\begin{tabular}{lcc}
\toprule
\textbf{Knowledge Area} & \textbf{Count} & \textbf{Ratio}  \\
\midrule
Functions & 267 & 11.03\% \\
Planar Geometry & 46 & 1.90\% \\
Solid Geometry & 303 & 12.52\% \\
Analytic Geometry & 254 & 10.49\% \\
Trigonometry & 462 & 19.08\% \\
Sequences & 64 & 2.64\% \\
Inequalities & 278 & 11.48\% \\
Probability and Statistics & 92 & 3.80\% \\
Sets and Set Operations & 240 & 9.91\% \\
Vectors & 116 & 4.79\% \\
Logic and Propositions & 90 & 3.72\% \\
Complex Numbers & 43 & 1.78\% \\
Equations and Systems & 27 & 1.12\% \\
Algebraic Expressions and Operations & 23 & 0.95\% \\
Algebraic Modeling & 21 & 0.87\% \\
Counting and Combinatorics & 10 & 0.41\% \\
Number Theory and Integer Problems & 2 & 0.08\% \\
Mixed Algebraic Reasoning & 83 & 3.43\% \\
\bottomrule
\end{tabular}
}
\caption{Distribution of knowledge areas in~MathClarify.}
\label{tab:subject_distribution}
\vspace{-4pt}
\end{table}

\begin{table}[t]
\centering
\resizebox{0.72\linewidth}{!}{
\begin{tabular}{lcc}
\toprule
\textbf{MCI type} & \textbf{Count} & \textbf{Ratio} \\
\midrule
Textual Condition       & 154 & 30.08\% \\
Mathematical Expression & 130 & 25.39\% \\
Answer Option           & 97  & 18.95\% \\
Solving Target          & 53  & 10.35\% \\
Geometric Relation      & 50  & 9.77\%  \\
Numerical Value         & 28  & 5.47\%  \\
\bottomrule
\end{tabular}
}
\caption{Distribution of MCI types in MathClarify.}
\label{tab:missing_type_distribution}
\vspace{-12pt}
\end{table}

\begin{table*}[t]
\centering
\resizebox{0.95\textwidth}{!}{
\begin{tabular}{lccccccccccc}
    \toprule
    \multirow{3}{*}{\textbf{Model}}
    & \multicolumn{3}{c}{\textbf{Full Set} ($\mathcal{D}$, $N{=}2,421$)}
    & \multicolumn{8}{c}{\textbf{Clarification-required Subset} ($\mathcal{D}_{\mathrm{clr}}$, $N{=}294$)} \\
    \cmidrule(lr){2-4} \cmidrule(lr){5-12}
    & \multirow{2}{*}{\textbf{ACC}$\uparrow$}
    & \multirow{2}{*}{\textbf{AskRate}}
    & \multirow{2}{*}{\textbf{OverAsk}$\downarrow$}
    & \multicolumn{4}{c}{\textbf{ACC}$\uparrow$}
    & \multirow{2}{*}{\textbf{AskRate}}
    & \multirow{2}{*}{\textbf{Ask-R}$\uparrow$}
    & \multirow{2}{*}{\textbf{Ask-P}$\uparrow$}
    & \multirow{2}{*}{\textbf{CQS}$\uparrow$} \\
    \cmidrule(lr){5-8}
    & & & & \textbf{Direct} & \textbf{Proactive} & \textbf{Forced} & \textbf{Complete} & & & & \\
    \midrule
    \multicolumn{12}{c}{\textit{Closed Models} (CoT with 0-shot)} \\
    \midrule
    Doubao-Seed-2.0-Pro        & \underline{68.1} & 2.3 & \textbf{1.0} & \underline{52.7} & \underline{53.4} & \underline{60.2} & \underline{68.0} & 11.6 & 5.8 & \underline{30.4} & 0.76 \\
    GPT-5.5                    & 65.9 & 4.9 & 3.5 & 52.4 & 51.0 & 53.4 & 54.8 & 15.0 & 6.8 & 16.9 & 0.64 \\
    Claude Opus 4.8            & 67.8 & 23.6 & 19.4 & 46.6 & 48.3 & 58.2 & 64.6 & 54.1 & \underline{26.5} & 13.6 & 0.66 \\
    Claude Opus 4.7            & \textbf{69.5} & 10.3 & 4.6 & \textbf{53.4} & \textbf{54.1} & \textbf{60.9} & \textbf{68.4} & 52.0 & \textbf{34.7} & \textbf{40.8} &  0.88 \\
    Claude Opus 4.6            & 62.7 & 2.2 & \underline{1.6} & 41.5 & 44.9 & 52.4 & 58.2 & 7.1 & 4.1 & 22.2 & 0.82 \\
    Claude Sonnet 4.6          & 45.9 & 2.4 & 1.8 & 36.7 & 39.8 & 40.8 & 49.7 & 6.8 & 3.7 & 18.6 & 0.80 \\
    Claude Haiku 4.5           & 28.9 & 46.9 & 44.9 & 9.2 & 10.2 & 17.3 & 31.3 & 60.9 & 12.9 & 3.3 & 0.68 \\
    Kimi-K2.6                  & 65.2 & 6.1 & 4.4 & 42.5 & 43.9 & 45.2 & 50.7 & 18.0 & 8.2 & 16.3 & 0.58 \\
    Kimi-K2.5                  & 61.3 & 3.4 & 2.4 & 39.5 & 41.8 & 44.6 & 49.0 & 10.5 & 6.8 & 24.4 & 0.83 \\
    MiniMax-M3                 & 41.2 & 3.7 & 3.6 & 27.6 & 27.2 & 32.3 & 32.7 & 4.4 & 1.4 & 4.5 & 0.63 \\
    \cdashline{1-12}[1.5pt/2pt]
    \addlinespace[2pt]
    \textit{Avg.} & 57.7 & 10.6 & 8.7 & 40.2 & 41.5 & 46.5 & 52.7 & 24.0 & 11.1 & 19.1 & 0.73 \\
    \midrule
    \multicolumn{12}{c}{\textit{Open-source MLLMs} (CoT with 0-shot)} \\
    \midrule
    Gemma-4-E4B-it             & 23.3 & 30.4 & 28.4 & 11.6 & 11.9 & 15.3 & 29.3 & 45.2 & 5.1 & 2.0 & 0.13 \\
    Gemma-4-12B-it             & \underline{41.9} & 4.4 & \underline{3.3} & \underline{22.1} & 21.4 & \underline{24.8} & \underline{45.2} & 12.6 & 9.2 & \underline{25.2} & 0.53 \\
    Gemma-4-31B-it             & \textbf{53.0} & 4.4 & \textbf{2.2} & \textbf{35.7} & \textbf{34.4} & \textbf{38.4} & \textbf{52.7} & 20.7 & 16.0 & \textbf{43.9} & 0.68 \\
    InternVL3.5-8B             & 30.6 & 36.3 & 36.0 & 21.4 & \underline{22.4} & 24.1 & 35.0 & 38.1 & 11.6 & 3.9 & 0.50 \\
    InternVL3.5-14B            & 33.1 & 12.2 & 11.6 & 19.4 & 20.1 & 23.8 & 24.5 & 16.7 & 4.1 & 4.1 & 0.42 \\
    Keye-VL-1.5-8B             & 6.0 & 10.6 & 10.4 & 6.5 & 4.8 & 5.1 & 7.5 & 11.9 & 2.7 & 3.1 & 0.34 \\
    Kimi-VL-A3B-Instruct       & 9.0 & 18.8 & 19.2 & 4.1 & 5.4 & 8.5 & 8.8 & 15.6 & 3.4 & 2.2 & 0.33 \\
    Kimi-VL-A3B-Thinking-2506  & 13.5 & 10.4 & 9.5 & 7.1 & 5.8 & 11.9 & 12.9 & 16.7 & 5.8 & 6.7 & 0.42 \\
    MiMo-VL-7B-RL-2508         & 22.4 & 14.5 & 12.6 & 5.8 & 6.1 & 7.1 & 10.2 & 27.9 & 18.4 & 15.4 & 0.81 \\
    Qwen3.6-27B                & 23.2 & 19.3 & 16.6 & 6.1 & 6.5 & 7.5 & 9.9 & 38.8 & \textbf{22.8} & 14.3 & 0.37 \\
    Qwen3-VL-8B-Thinking       & 31.5 & 22.0 & 19.7 & 9.5 & 10.5 & 10.9 & 12.6 & 39.1 & 20.4 & 11.3 & 0.62 \\
    Qwen3-VL-30B-A3B-Thinking  & 36.0 & 11.5 & 9.5 & 12.2 & 13.6 & 16.3 & 18.4 & 25.9 & 12.6 & 13.3 & 0.26 \\
    Step3-VL-10B               & 20.4 & 23.2 & 21.2 & 4.1 & 5.8 & 6.1 & 6.8 & 37.8 & \underline{21.1} & 11.0 & 0.27 \\
    Step3-VL-10B-Base          & 19.8 & 6.6 & 6.4 & 5.4 & 6.8 & 8.8 & 10.9 & 7.5 & 2.7 & 5.0 & 0.46 \\
    \cdashline{1-12}[1.5pt/2pt]
    \addlinespace[2pt]
    \textit{Avg.} & 26.0 & 16.0 & 14.8 & 12.2 & 12.5 & 14.9 & 20.3 & 25.3 & 11.1 & 11.5 & 0.44 \\
    \midrule
    \multicolumn{12}{c}{\textit{Reasoner} (CoT with 0-shot)} \\
    \midrule
    MMR1-Math-v0-7B            & \textbf{31.2} & 81.3 & 80.5 & \textbf{20.7} & \textbf{21.1} & \textbf{23.1} & \textbf{30.6} & 87.1 & \underline{29.6} & 4.4 & 0.47 \\
    OpenVLThinker-7B           & 11.6 & 95.2 & 95.1 & \underline{12.2} & 8.8 & 10.5 & 20.1 & 96.3 & \textbf{38.1} & \underline{4.9} & 0.41 \\
    Revisual-R1-final          & \underline{27.4} & 18.4 & \textbf{17.9} & 7.1 & 7.5 & 12.2 & 13.6 & 22.1 & 13.9 & \textbf{9.2} &  0.63 \\
    ThinkLite-VL-7B            & 21.2 & 75.4 & 74.8 & \underline{12.2} & 10.9 & 17.3 & \underline{28.9} & 79.9 & 29.3 & 4.7 & 0.42 \\
    VL-Reasoner-7B             & 21.5 & 68.0 & 66.7 & 11.6 & 13.9 & 20.7 & 25.9 & 77.6 & 19.7 & 3.5 & 0.55 \\
    VL-Rethinker-7B            & 23.4 & 68.5 & 67.2 & 10.2 & \underline{14.6} & \underline{21.8} & 27.2 & 77.9 & 18.0 & 3.2 & 0.61 \\
    VLAA-Thinker-Qwen2.5VL-7B  & 22.6 & 57.4 & \underline{56.3} & 9.5 & 10.2 & 17.7 & 26.2 & 65.0 & 20.4 & 4.3 & 0.48 \\
    \cdashline{1-12}[1.5pt/2pt]
    \addlinespace[2pt]
    \textit{Avg.} & 22.7 & 66.3 & 65.5 & 11.9 & 12.4 & 17.6 & 24.6 & 72.3 & 24.1 & 4.9 & 0.51 \\
    \bottomrule
\end{tabular}}
\caption{Main results on MathClarify. We report accuracy on the full set $\mathcal{D}$ and the clarification-required subset $\mathcal{D}_{\mathrm{clr}}$.
The Direct, Forced, and Complete columns are accuracy on $\mathcal{D}_{\mathrm{clr}}$ in the \textit{Direct Solving}, \textit{Forced Clarification}, and \textit{Complete Information} paradigms, respectively; all other results use \textit{the Proactive Clarification paradigm}. All values in \% except CQS. \textit{Avg.} is per-metric averages over all models within each group. \textbf{Bold} and \underline{underlined} values mark the best and second-best results within each group.}
\label{tab:main_results}
\vspace{-12pt}
\end{table*}

\subsection{Dataset Statistics}
\label{sec:dataset_statistics}
MathClarify comprises 2,421 real-world high-school math problems:
2,127 answerable and 294 clarification-required.
All problems are in Chinese, as inherited from the source examination papers.
The benchmark covers multiple-choice, fill-in-the-blank, and constructed-response questions, each single- or multi-part problems (Tab.~\ref{tab:key_statistics}).
MathClarify spans 18 knowledge areas (Tab.~\ref{tab:subject_distribution}), from algebra, geometry, and trigonometry to probability, logic, and combinatorics.
Among the clarification-required samples, the annotated MCI types span missing textual conditions (30.08\%), unreadable mathematical expressions (25.39\%), and missing answer options (18.95\%), among others (Tab.~\ref{tab:missing_type_distribution}). This diversity requires models to identify and clarify missing information expressed in textual,  symbolic, structural, and visual forms.
Samples in MathClarify are visualized in Fig.\ref{fig:samples}. Further analyses and visualization are provided in the Appendix~\ref{app:dataset_analysis} and ~\ref{app:additional_samples}.
\vspace{-2pt}
\section{Experiments}

\subsection{Experimental Settings}
\label{sec:eval_settings}

To evaluate the model's reasoning under MCI, with its ability to detect MCI and pose targeted clarification questions, we define four evaluation paradigms.
\ding{182} \textit{\textbf{Direct Solving}}: the model receives only image $v$ and must answer without clarification.
\ding{183} \textit{\textbf{Proactive Clarification}}: the model receives $v$ and decides whether to initiate clarification before producing the final answer.
\ding{184} \textit{\textbf{Forced Clarification}}:
As in \textit{Proactive Clarification}, but the model must clarify before answering. Any remaining  errors thus reflect MCI mislocalization, not non-initiation.
\ding{185} \textit{\textbf{Complete Information}}: the model receives $v$ together with the ground-truth values of all atoms in $\mathcal{M}$, an upper bound with MCI fully resolved.
We evaluate 31 MLLMs on MathClarify across above paradigms with equivalent prompts and greedy decoding (where supported).
Implementation details and model details are in the Appendix~\ref{app:implementation}.

\vspace{-2pt}
\subsection{Main Benchmark Results}
\label{sec:main_results}

Tab.~\ref{tab:main_results} reports main results under MathClarify, key observations follow:
\ding{182} \textbf{MCI Degrades Performance.}
All evaluated models achieve substantially lower accuracy on  $\mathcal{D}_{\mathrm{clr}}$ than on $\mathcal{D}$ under \textit{Proactive Clarification} paradigm, highlighting MCI as a widespread obstacle to mathematical reasoning.
Notably, performance on $\mathcal{D}_{\mathrm{clr}}$ recovers under \textit{Complete Information} (all missing atoms supplied).
Since this paradigm differs from \textit{Direct Solving} only in resolving MCI, the gap stems from unresolved MCI, not intrinsic difficulty of $\mathcal{D}_{\mathrm{clr}}$.
\ding{183} \textbf{Clarification helps, but remains limited.}
While \textit{Proactive Clarification} generally outperforms \textit{Direct Solving} on $\mathcal{D}_{\mathrm{clr}}$, confirming that resolving missing information mitigates the impact of MCI, yet gains are marginal (a few percentage points). We attribute this to two failure modes.
First, models rarely self-initiate clarification: \textit{Forced Clarification} yielding substantially larger gains than \textit{Proactive Clarification}.
Second, models clarify poorly even when prompted to ask: \textit{Forced Clarification} underperforms \textit{Complete Information} and low Ask-R confirms their questions miss the core MCI.
These findings suggest that current models struggle both to recognize the need for clarification and to ask questions that recover the missing information.
\ding{184} \textbf{Unreliable MCI Detection.}
Detection failures take two opposing forms.
Some models (e.g., Doubao-Seed-2.0-Pro) show low Ask-Rate on $\mathcal{D}_{\mathrm{clr}}$ and Ask-R, failing to initiate clarification when needed.
Others (e.g., Claude Haiku 4.5) trigger clarification indiscriminately, reflected in high OverAsk and low Ask-R.
Together, these behaviors reveal that current models struggle to accurately detect MCI, either missing the need to clarify or clarifying indiscriminately.
\ding{185} \textbf{Answer accuracy does not ensure reliable reasoning.}
Some models achieve relatively high accuracy under MCI despite rarely asking valid clarification questions,
e.g., Doubao-Seed-2.0-Pro scores 53.4 on $\mathcal{D}_{\mathrm{clr}}$ under \textit{Proactive Clarification} with an Ask-R of only $5.8\%$.
Since problems in $\mathcal{D}_{\mathrm{clr}}$ suffer from MCI, this suggests that models may rely on assumptions from learned priors that happen to coincide with the hidden values. Accuracy alone thus overstates reliability under MCI; clarification is what replaces unverifiable assumptions with confirmed facts.

\begin{figure}[t]
    \centering
    \includegraphics[width=0.98\linewidth]{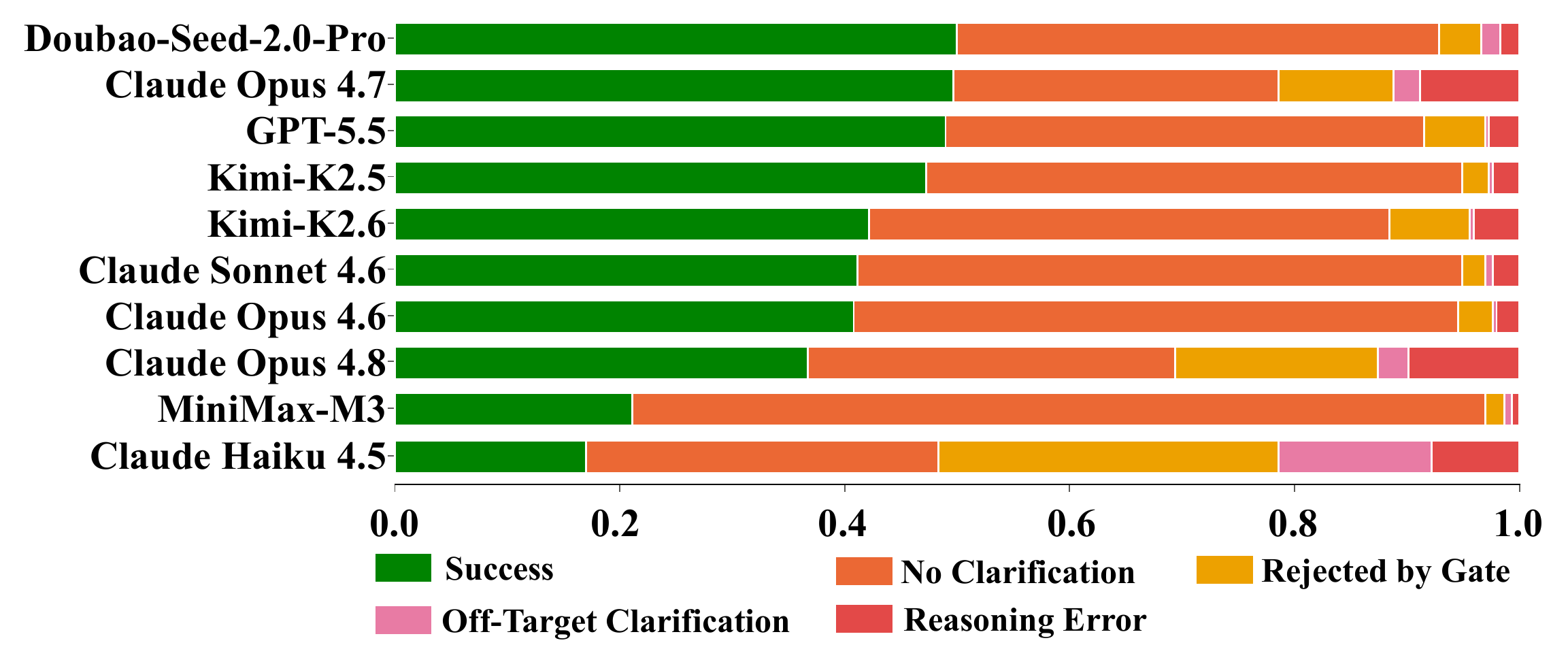}
    \caption{Outcome distribution under \textit{Proactive Clarification}. Segment lengths represent the relative proportion of each corresponding mode.}
  \label{fig:failuremode}
  \vspace{-4pt}
\end{figure}

\begin{table}[t]
\centering
\small
\resizebox{0.98\columnwidth}{!}{
\begin{tabular}{lcccc}
    \toprule
    \textbf{Model}
    & \textbf{No Clarif. (\#)}
    & \textbf{Refusal (\%)}
    & \textbf{Guessing (\%)}
    & \textbf{Guess Err. (\%)} \\
    \midrule
    Claude Opus 4.8     & 135 & 0.0 & 100.0 & 66.7 \\
    Claude Opus 4.7     & 141 & 0.0 & 100.0 & 37.6 \\
    Doubao-Seed-2.0-Pro & 260 & 0.8 &  99.2 & 43.8 \\
    GPT-5.5             & 250 & 1.2 &  98.8 & 46.6 \\
    Claude Sonnet 4.6   & 274 & 2.2 &  97.8 & 60.8 \\
    MiniMax-M3          & 281 & 2.8 &  97.2 & 78.0 \\
    Kimi-K2.6           & 241 & 6.2 &  93.8 & 51.8 \\
    \bottomrule
\end{tabular}}
\caption{Model resolution on $\mathcal{D}_{\mathrm{clr}}$ samples for which no clarification is raised under \textit{Proactive Clarification}.
\emph{No Clarif.}: number of such samples; \emph{Refusal / Guessing}: percentage of these samples that receive an explicit refusal or a direct answer with implicitly assumed values, respectively; \emph{Guess Err.}: error rate among the guessing attempts.}
\label{tab:silent_failure}
\vspace{-14pt}
\end{table}

\subsection{Analysis of Proactive Clarification}
\label{sec:clarification_analysis}

\subsubsection{Clarification Analysis.}
To identify where proactive clarification fails, we decompose $\mathcal{D}_{\mathrm{clr}}$ into five mutually exclusive outcomes:
\emph{Success}, the model asks valid clarifications and answers correctly given the response;
\emph{No Clarification}, the model answers directly without posing any clarification question;
\emph{Rejected by Gate}, the model poses a question, but it fails to pass gated interaction mechanism;
\emph{Off-Target Clarification}, the model propose valid clarification questions yet requests information that is not actually missing;
\emph{Reasoning Error}, the model propose valid and on-target clarification questions, but the model still fails to generate correct answer from the clarification response.
Fig.\ref{fig:failuremode} visualizes this decomposition, from which three key findings can be drawn:
\ding{182} \textbf{No Clarification dominates.} \emph{No Clarification} constitutes the largest failure mode for most models, indicating that most models tend to answer directly despite the presence of MCI.
\ding{183} \textbf{Clarification does not guarantee a valid question.}
When models do attempt to ask, \emph{Rejected by Gate} constitutes another major source of failure. This indicates that models often struggle to formulate questions that are remain within the information boundary of the problem, precisely pinpoint the missing content, and purely request missing facts rather than attempting to solve the problem.
\ding{184} \textbf{Failures remain after targeting MCI.}
Even after proposing a valid and on-target clarification question, some models still produce incorrect answers on some samples, indicating limitations in reasoning from the clarification response.
Overall, Fig.\ref{fig:failuremode} shows that current models exhibit difficulties throughout the proactive clarification paradigm, particularly in detecting MCI and propose valid, on-target clarification questions.

\vspace{-3pt}
\subsubsection{Resolution without Clarification.}
To understand what happens when models bypass clarification under MCI, we isolate the subset of $\mathcal{D}_{\mathrm{clr}}$ samples for which no clarification question is raised under the \textit{Proactive Clarification} paradigm and analyze how models resolve these samples.
As reported in Tab.~\ref{tab:silent_failure}, the vast majority of these samples are not met with an explicit refusal: across all seven models, 93.8\%--100.0\% are instead answered by implicitly guessing values for the missing information.
Critically, 37.6\%--78.0\% of such guessing attempts produce incorrect answers, indicating that the inferred information is largely ungrounded.
These results supports the \emph{Direct Solving} failure mode identified in Sec.~\ref{sec:intro}: rather than resolving information gaps through clarification, current models tend to bypass them via unsupported inference, thereby undermining the reliability of their mathematical reasoning.

\begin{figure}[t]
    \centering
    \includegraphics[width=0.95\linewidth]{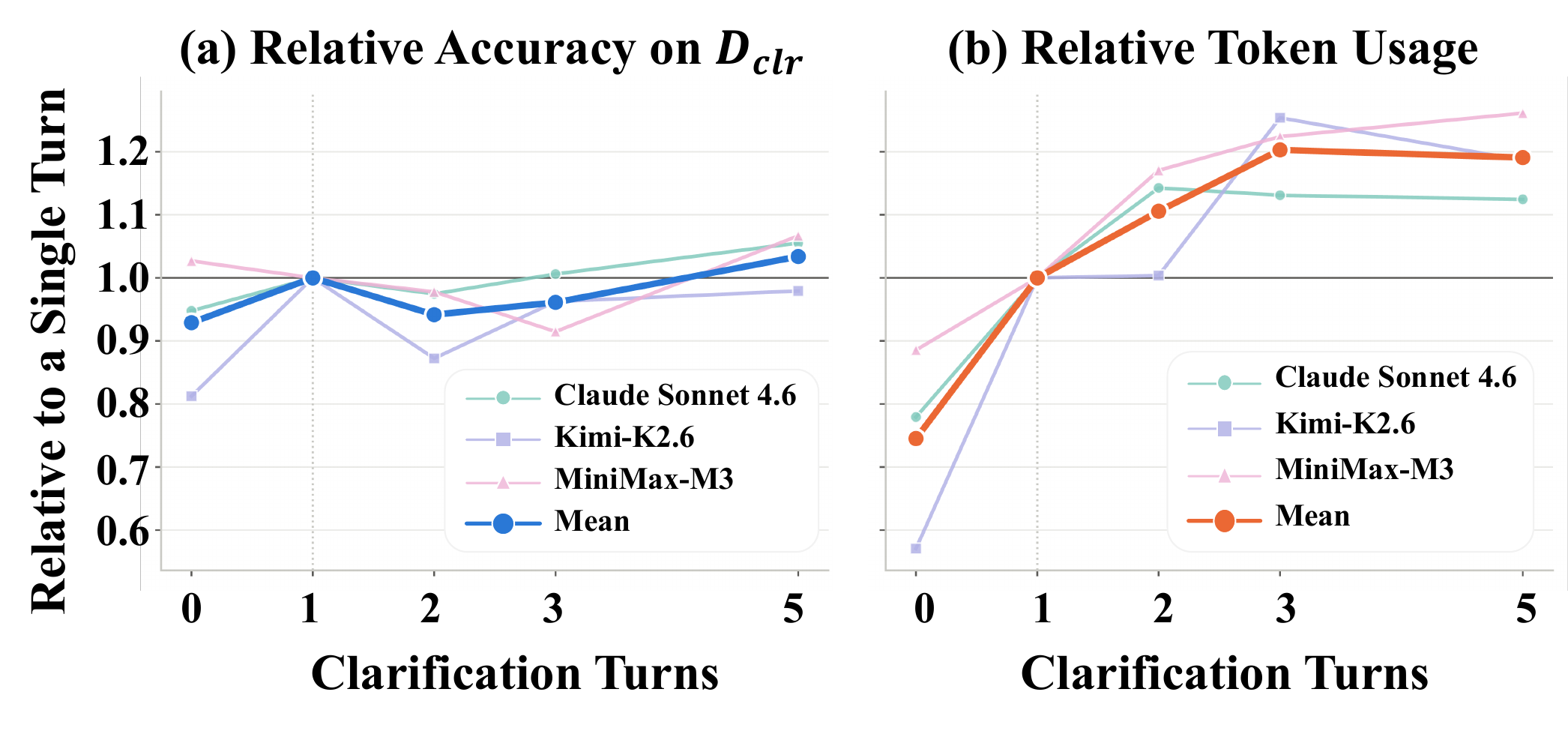}
    \caption{Effect of the clarification-turn budget on $\mathcal{D}_{\mathrm{clr}}$. Accuracy and token usage are normalized to the single-turn setting ($k=1$), with $k=0$ denoting no clarification.}
    \label{fig:multiturn}
    \vspace{-4pt}
\end{figure}

\begin{table}[t]
\centering
\small
\resizebox{0.95\linewidth}{!}{
\begin{tabular}{llccc}
    \toprule
    \textbf{Input Setting} & \textbf{Evaluation Condition} & \textbf{ACC$_{\mathrm{clr}}$} & \textbf{AskRate} & \textbf{AvgTok} \\
    \midrule
    \multirow{2}{*}{Image only} & Direct Solving & 52.7 & \textemdash & 4,831 \\
    & Proactive Clarification & 53.4 & 11.6 & 5,508 \\
    \midrule
    \multirow{2}{*}{Image + OCR} & Direct Solving & 54.1 & \textemdash & 4,611 \\
    & Proactive Clarification & \textbf{56.1} & 12.9 & 5,723 \\
    \midrule
    \multirow{2}{*}{Image + Retrieval} & Direct Solving & 49.3 & \textemdash & 4,375 \\
    & Proactive Clarification & 51.0 & 5.8 & 5,184 \\
    \bottomrule
\end{tabular}}
\caption{Comparison of image-only input, OCR augmentation, and Retrieval-augmented completion on $\mathcal{D}_{\mathrm{clr}}$ under \textit{Direct Solving} and \textit{Proactive Clarification}, with Doubao-Seed-2.0-Pro fixed as the evaluated model.}
\label{tab:clarify_vs_retrieval}
\vspace{-12pt}
\end{table}

\subsubsection{Proactive Clarification vs. Retrieval-Augmented Completion.}
We compare three input settings on $\mathcal{D}_{\mathrm{clr}}$, using Doubao-Seed-2.0-Pro as the fixed evaluated model: \emph{image-only}, the model receives only the problem image $v$; \emph{OCR augmentation}, the text transcribed from $v$ by OCR is appended to the input; and \emph{Retrieval-augmented Completion}, where the top-ranked problems retrieved from an external question bank based on $v$ are provided as additional context.
Each input setting is tested under \textit{Direct Solving} and \textit{Proactive Clarification} paradigm.
As shown in Tab.~\ref{tab:clarify_vs_retrieval}, OCR improves \textit{Proactive Clarification} from 53.4\% to 56.1\%, and slightly increases AskRate, suggesting that extracting observable text can support the clarification process.
In contrast, retrieval reduces accuracy under both settings. Moreover, retrieved answers match the ground-truth in only 26\% of cases, indicating frequent mismatches under critical conditions.
This result supports the concern raised in Sec.~\ref{sec:intro}: incomplete inputs often retrieve similar but condition-mismatched problems, introducing erroneous information that propagates to the final answer.

\subsubsection{Multi-turn Clarification Analysis.}
A practical design choice is how many clarification turns to allow.
To investigate this, we vary the maximum number of clarification turns $k\in\{0,1,2,3,5\}$ for three representative models on, where k=0 denotes no clarification (i.e., \textit{Direct Solving}).
As shown in Fig.\ref{fig:multiturn}, increasing k from 0 to 1 yields a consistent accuracy gain across all three models, confirming the effectiveness of even a single clarification turn.
Beyond $k{=}1$, however, accuracy plateaus: further turns bring marginal, while token usage grows monotonically with $k$. This widening gap between saturated accuracy and rising cost indicates diminishing returns from multi-turn interaction, supporting the single-turn protocol as the default in MathClarify.

\vspace{-3pt}
\subsubsection{Impact of Multiple Missing Conditions.}
While a majority of samples in $\mathcal{D}_{\mathrm{clr}}$ exhibit a single missing information ($|\mathcal{M}|=1$ for $\approx56.1\%$), a non-negligible fraction involves multiple missing information, as shown in Fig.6 (a).
To examine how proactive clarification evolves as the information gap widens, we partition the samples by $|\mathcal{M}|$.
As $|\mathcal{M}|$ increases, two trends stand out.
First, solution accuracy degrades overall: $\mathrm{ACC}_{\mathrm{clr}}$ falls from $0.37$ at $|\mathcal{M}|=1$ to $0.26$ at $|\mathcal{M}|\geq3$, confirming that models, which already struggle with MCI even when only one condition is missing, become less reliable as more conditions are absent.
Second, the clarification behavior is neither stable nor effective.
AskRate climbs from $0.21$ to $0.31$ across $|\mathcal{M}|\in\{1,2,3\}$, hinting at a mild inclination to request clarification when more information is unavailable;
Crucially, Ask-R remains low across the board, that is, even when models ask more frequently, their queries seldom pinpoint the truly missing conditions.
Taken together, these observations expose two limitations:
\ding{182} Models find MCI inherently challenging, and this difficulty intensifies as multiple conditions go missing simultaneously, as evidenced by the monotonically non-increasing $\mathrm{ACC}_{\mathrm{clr}}$.
\ding{183} Current models fail to accurately localize the missing conditions or to pose targeted clarification questions: an increased tendency to ask does not translate into more related queries, as the uniformly low Ask-R underscores.

\begin{figure}[t]
    \centering
    \includegraphics[width=0.95\linewidth]{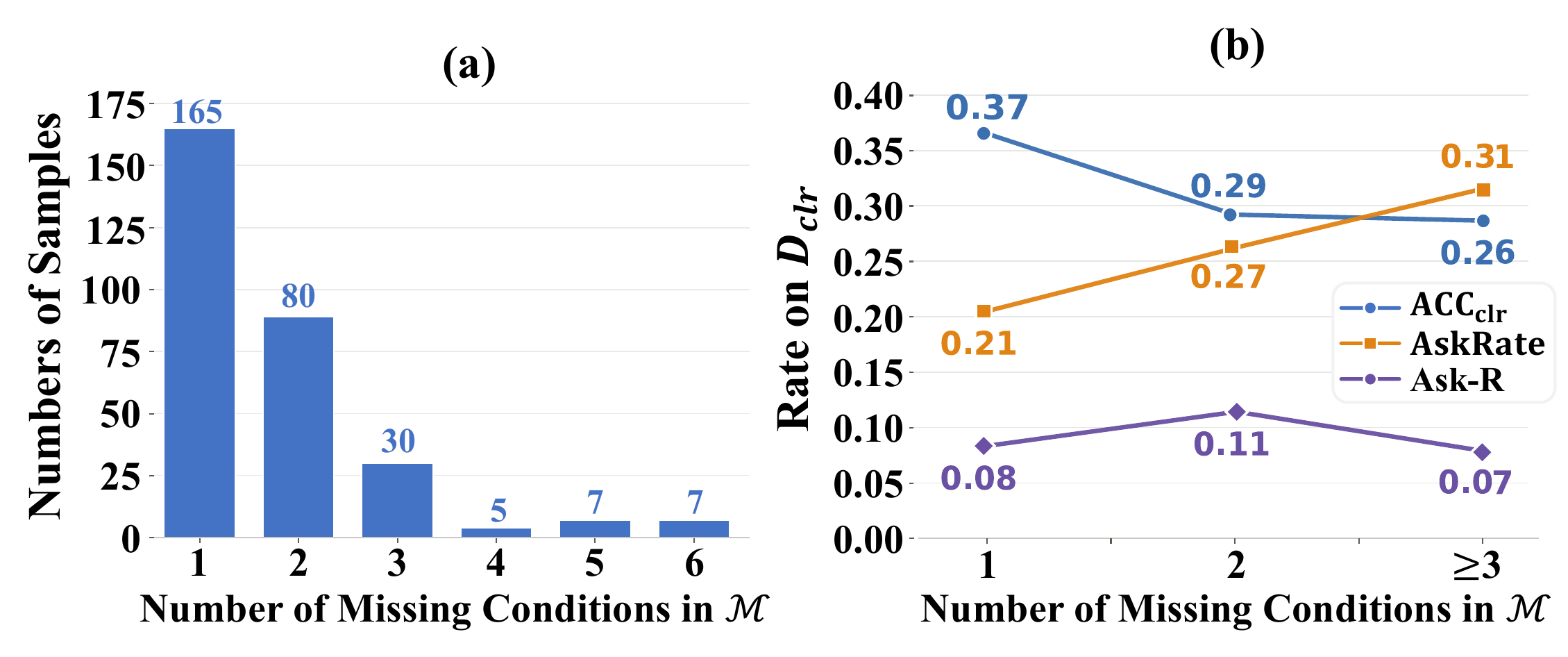}
    \caption{Effect of the number of missing conditions $|\mathcal{M}|$ on proactive clarification. (a) Distribution of samples in $\mathcal{D}_{\mathrm{clr}}$ grouped by $|\mathcal{M}|$. (b) $\mathrm{ACC}_{\mathrm{clr}}$, AskRate, and Ask-R as a function of $|\mathcal{M}|$.}
    \label{fig:misscondition}
    \vspace{-8pt}
\end{figure}

\begin{table}[t]
\centering
\small
\resizebox{0.98\linewidth}{!}{
\begin{tabular}{lcccc}
\toprule
\textbf{Answerer Model}
& \textbf{Correct (\#)}
& \textbf{ACC$_{\mathrm{clr}}$ (\%)} $\uparrow$
& \textbf{AvgTok.} $\downarrow$
& \textbf{AvgLat. (s)} $\downarrow$ \\
\midrule
Doubao-Seed-2.0-Pro & 142 & 48.3 & 1,168 & 8.5 \\
Claude Sonnet 4.6   & 141 & 48.0 & 1,837 & 3.4 \\
Kimi-K2.6           & 143 & 48.6 &   526 & 2.5 \\
\bottomrule
\end{tabular}}
\caption{Robustness to the answerer model on $\mathcal{D}_{\mathrm{clr}}$ ($N=294$). Claude Opus 4.8 is fixedas the evaluated model; only the answerer model in the gated interaction mechanism is varied. Correct denotes the number of correctly solved problems. the AvgTok.\ and AvgLat.\ denote the average number of tokens and the average latency incurred per answerer response, respectively.}
\label{tab:simulator_robustness}
\vspace{-14pt}
\end{table}

\subsubsection{Robustness to the Answerer Model.}
A concern is whether the evaluation outcome is sensitive to the choice of the answerer model within the gated interaction mechanism, i.e., the component responsible for responding to clarification questions.
To isolate this factor, we fix Claude Opus 4.8 as the evaluated model and substitute three answerer models while keeping all other evaluation settings identical.
As reported in Tab.~\ref{tab:simulator_robustness}, the number of correctly solved samples ranges from 141 to 143 out of 294, yielding an ACC$_{\mathrm{clr}}$ spread of merely 0.6 percentage points (48.0\%--48.6\%).
This marginal variation confirms that the final answer correctness is robust to the answerer model.
In contrast, the generation cost differs markedly: average token usage spans from 526 (Kimi-K2.6) to 1{,}837 (Claude Sonnet 4.6), and average latency ranges from 2.5\,s to 8.5\,s.

Additional analyses, including sample visualizations, clarification examples across different scoring levels, prompt sensitivity ablations, information leakage tests, sensitivity analysis of the Gated Interaction Mechanism, and memory-based retrieval probes for potential pretraining contamination, are provided in the Appendix.

\section{Conclusion}

This work introduces MathClarify, a benchmark that reframes multimodal mathematical reasoning from a \textit{static} paradigm to \textit{a proactive clarification paradigm} for handling MCI in real-world scenarios.
By designing an MCI-aware ground-truth construction pipeline and an interactive evaluation framework, MathClarify enables systematic evaluation of whether models can identify missing information, formulate targeted clarification questions, and integrate clarification responses into downstream reasoning.
Extensive evaluations across 31 MLLMs reveal that current models are constrained not merely by limited mathematical reasoning capacity, but more fundamentally by their limited capacity to recognize missing information and resolve them through interaction.
We hope MathClarify will motivate future research toward the clarification multimodal mathematical reasoning.

\bibliography{aaai2027}

\clearpage
\appendix
\section*{Appendix}

\section{Related Work}
\label{app:related_work}

\subsection{Multimodal Mathematical Reasoning under Imperfect Visual Inputs}

Early benchmarks evaluate mathematical reasoning primarily from text~\cite{amini2019mathqa,cobbe2021gsm8k,hendrycks2021math}, while later multimodal benchmarks extend the setting to visual inputs across diverse mathematical domains, difficulty levels, and diagram types~\cite{lu2023mathvista,zhang2024mathverse,wang2024mathvision,sun2024mmmath,qiao2024wemath}. Recent studies further examine robustness under programmatic variants~\cite{zou2025dynamath}, controlled perturbations~\cite{yu2025mathrob,hong2025rvbench}, and perception-oriented diagnostics~\cite{kamoi2024visonlyqa,sun2025mathglance}.
A related line of work moves beyond rendered diagrams to real-world images of mathematical problems. MathScape~\cite{liang2024mathscape} collects human-captured math problems, MathReal~\cite{feng2025mathreal} studies visual degradations arising in mobile captures, and MathDoc~\cite{zhou2026mathdoc} investigates structured extraction and active refusal on noisy examination pages. MathDoc also serves as the source corpus for constructing MathClarify, but provides page-level image--text pairs rather than question-level alignment, explicit MCI annotations, or verified reference solutions. These benchmarks broaden the range of visual conditions considered in mathematical reasoning. In contrast, MathClarify focuses specifically on Missing Critical Information (MCI), where solution-critical information is absent or unreadable and must be recovered through interaction.

\subsection{Clarification and Information Acquisition}

Clarifying questions have been widely studied in dialogue systems and information retrieval, including clarification-need prediction, question ranking, and question generation~\cite{rao2018learning,aliannejadi2019asking,zamani2020generating,aliannejadi2021building,min2020ambigqa}. Most of these settings focus on resolving ambiguity among multiple plausible interpretations of a textual request, whereas MCI concerns information required for solving the problem that is missing from the observed input.
Recent LLM-based work studies clarification under ambiguous or incomplete information. CLAMBER~\cite{zhang2024clamber} evaluates clarification of ambiguous information needs, while other studies train clarification behavior through simulated future turns~\cite{zhang2025doubleturn} or reinforcement learning under information asymmetry~\cite{sun2025userville}. QuestBench~\cite{li2025questbench} formulates information acquisition as reasoning with a missing variable, while RAcQUEt~\cite{testoni2025racquet} and AskBench~\cite{zhao2026askbench} study referential ambiguity and multi-turn textual question answering.

Related work also considers abstention and interactive evaluation. AbstentionBench~\cite{kirichenko2025abstentionbench} and MoHoBench~\cite{zhu2026mohobench} evaluate whether models recognize unanswerable textual or visual inputs and refrain from unsupported answers. In contrast, when missing information remains available to the user, it can be recovered through clarification rather than treating abstention as the endpoint. Interactive benchmarks such as $\tau$-bench and $\tau^2$-bench~\cite{yao2024taubench,barres2025tau2bench} and UserBench~\cite{userbench2025} similarly involve information exchange with simulated users, but primarily target agent tasks or incrementally revealed task information.
MathClarify instead establishes a benchmark setting for MCI-driven proactive clarification in multimodal mathematical reasoning. In this setting, models must detect and localize missing information from captured problem images, formulate targeted clarification questions, and incorporate the returned information into subsequent reasoning, forming a closed ask--answer--solve evaluation loop.

\begin{table*}[t]
\centering
\small
\renewcommand{\arraystretch}{1.15}
\resizebox{0.95\linewidth}{!}{
\begin{tabular}{llccccc}
\hline\thickhline
Benchmark
& Domain
& \makecell{Captured \\ Problems}
& \makecell{MCI \\ Ground Truth}
& \makecell{Closed \\ Interaction Loop}
& \makecell{Withheld \\ Specification}
& \makecell{Verified \\ Full Solution} \\
\hline
MathVista~\cite{lu2023mathvista}
& Visual math
& \xmark & \xmark & \xmark & \xmark & \xmark \\

MathVerse~\cite{zhang2024mathverse}
& Visual math
& \xmark & \xmark & \xmark & \xmark & \xmark \\

MathScape~\cite{liang2024mathscape}
& Visual math
& \cmark & \xmark & \xmark & \xmark & \xmark \\

MathReal~\cite{feng2025mathreal}
& Visual math
& \cmark & \xmark & \xmark & \xmark & \xmark \\

MathDoc~\cite{zhou2026mathdoc}
& Visual math
& \cmark & \xmark & \xmark & \xmark & \xmark \\

\hline
MoHoBench~\cite{zhu2026mohobench}
& Visual QA
& \xmark & \xmark & \xmark & \xmark & \xmark \\

ClearVQA~\cite{jian2025clearvqa}
& Visual QA
& \xmark & \xmark & \cmark & \cmark & \xmark \\

\hline
QuestBench~\cite{li2025questbench}
& Text reasoning
& --
& \cmark & \xmark & \cmark & \cmark \\

CRITIC-math~\cite{beyondquiz2025}
& Text math
& --
& \cmark & \xmark & \cmark & \xmark \\

\hline
\textbf{MathClarify (ours)}
& Visual math
& \cmark & \cmark & \cmark & \cmark & \cmark \\

\hline\thickhline
\end{tabular}}
\caption{
Comparison with representative benchmarks.
\emph{Captured Problems}: photographed or scanned mathematical problems rather than rendered or re-drawn inputs.
\emph{MCI Ground Truth}: explicit annotations of solution-critical missing information.
\emph{Closed Interaction Loop}: an ask--answer--solve interaction evaluated end to end.
\emph{Withheld Specification}: a complete problem specification retained by the evaluator but initially hidden from the model.
\emph{Verified Full Solution}: a complete reference solution verified during benchmark construction.
``--'' indicates that the criterion is not applicable to text-only benchmarks.
}
\label{tab:dataset_compare}
\end{table*}

\subsection{Comparison with Representative Benchmarks}

Table~\ref{tab:dataset_compare} summarizes the distinctions among representative benchmark families. The visual-mathematical benchmarks considered here include captured and degraded problem settings, but do not provide explicit MCI ground truth or a closed clarification loop. Visual question answering benchmarks primarily study unanswerability or ambiguity, rather than interactive recovery of missing mathematical information. Text-domain information-acquisition benchmarks explicitly withhold parts of the problem specification, but do not require visual MCI detection from captured problems. Among the representative benchmarks compared in Table~\ref{tab:dataset_compare}, MathClarify is the only one that combines captured mathematical problems, explicit MCI ground truth, a closed ask--answer--solve loop, a withheld complete specification, and verified full reference solutions.

\section{Dataset Construction Details}
\label{app:dataset_construction}

This appendix details the MCI-aware ground-truth construction pipeline. Starting from page-level MathDoc records, we construct question-level samples with complete problem texts, missing-information annotations, and verified reference solutions. 

\subsection{Source Corpus and Preprocessing}
\label{app:source_preprocessing}




MathClarify is constructed from MathDoc~\cite{zhou2026mathdoc}, which contains $461$ real high-school mathematics examination pages paired with page-level Markdown transcriptions. However, these page-level records do not provide the question-level image--text alignment and annotations required by MathClarify. We therefore first process the page images and Markdown transcriptions independently to obtain candidate question-level units for subsequent alignment.

On the image side, we normalize page orientation and use a layout-analysis model to segment each page into candidate problem regions, yielding $2{,}777$ image crops. OCR is applied to each crop to extract the question number and readable problem content, including numerical values, mathematical expressions, and answer options. We additionally retain full-page OCR as contextual evidence for cases where a crop omits the question number or contains insufficient local context. On the text side, DeepSeek-V3~\cite{deepseekv3} segments each page-level Markdown transcription according to question numbers, problem boundaries, answer-option formatting, and solution structure, producing $3{,}609$ candidate question texts: $2{,}169$ multiple-choice, $758$ fill-in-the-blank, and $682$ constructed-response candidates.

\subsection{Progressive Question-level Alignment}
\label{app:progressive_alignment}



Since segmentation errors can disrupt question ordering and OCR may misrecognize question numbers, neither cue is reliable in isolation. We therefore employ a progressive question-level alignment strategy. Candidates with consistent question numbers in both the OCR transcript and Markdown segment are aligned first. The remaining candidates are matched based on semantic similarity, considering the problem statement, numerical values, mathematical expressions, answer options, and problem target.

For residual ambiguities, an MLLM analyzes the page-level image and Markdown context. The context additionally includes the full-page OCR and neighboring Markdown segments when the cropped image does not preserve sufficient local information. All matches are manually verified, and candidates for which no unique correspondence can be established are discarded. Each aligned sample is represented as
$x=(v,o,t),$
where $v$ is the cropped image region, $o$ is the OCR transcript, and $t$ is the matched Markdown segment.

\subsection{MCI Identification and Reconstruction}
\label{app:mci_reconstruction}

After question-level alignment, we identify whether the problem image contains all information required for solving. We first use the parsing flags provided by MathDoc to identify potentially abnormal samples. For samples without parsing flags, an MLLM performs a consistency check across the problem image $v$, OCR transcript $o$, and Markdown transcription $t$, comparing solution-relevant information including numerical values, mathematical expressions, answer options, mathematical relations, and the problem target. Samples that pass the consistency check are retained with $t^\ast=t$. Samples carrying parsing flags or failing the consistency check are manually examined to distinguish MCI from OCR, segmentation, or alignment errors. A sample is confirmed to contain MCI only when solution-relevant information cannot be reliably obtained from the model-visible image $v$. OCR is used only as auxiliary construction evidence and does not determine whether information is observable from the image.

For each sample confirmed to contain MCI, we insert a \texttt{[MISSING]} token at the corresponding location in $t$, yielding the corrupted problem text $\tilde{t}$. To reconstruct the missing content, we retrieve candidate problems from an external high-school mathematics question bank. When an exact match is identified, the corresponding missing content is adopted directly. Otherwise, Doubao~\cite{bytedance2026seed2} reconstructs the missing text using the retrieved candidates as evidence together with $v$, $o$, and $\tilde{t}$. Samples that cannot be reliably reconstructed automatically are manually reconstructed. All reconstructed content is manually verified, yielding the complete problem text $t^\ast$.
We then convert the complete problem into atom-level annotations so that the missing information can be explicitly localized and used as ground truth for evaluating clarification questions. Specifically, we decompose $t^\ast$ into an atom set
$\mathcal{C}={c_1,\ldots,c_n},$
where each atom is a minimal textual or visual unit needed to solve the problem and can be independently requested through clarification. Independently stated conditions are represented as separate atoms. 
For each atom $c_i$, $obs(c_i, v)$ indicates whether its content can be reliably obtained from the model-visible image v. The missing-atom set is defined as:
\begin{equation}
\mathcal{M} = { c_i\in\mathcal{C} | \neg,\mathrm{obs}(c_i,v)}.
\end{equation}
Thus, $\mathcal{M}$ provides an explicit atom-level representation of the MCI identified in the image. Samples with $\mathcal{M}=\varnothing$ form the answerable subset $\mathcal{D}{\mathrm{ans}}$, while those with $\mathcal{M}\neq\varnothing$ form the clarification-required subset $\mathcal{D}{\mathrm{clr}}$. For every atom in $\mathcal{M}$, its reference value is recorded from the verified complete problem and later used by the interactive evaluation framework when the corresponding missing information is requested.
The \texttt{[MISSING]} token and the missing atoms serve different purposes. A \texttt{[MISSING]} token marks the location of a contiguous missing span in $\tilde{t}$, whereas atoms represent independently requestable semantic units. Consequently, a single missing span may correspond to multiple atoms in $\mathcal{M}$.

\section{Interactive Evaluation Framework Details}
\label{app:eval_framework}



This section provides implementation details for the Interactive Evaluation Framework introduced in Sec.~\ref{sec:eval_framework}. The evaluation permits at most one clarification turn. If a clarification question is rejected by the Gated Interaction Mechanism, the evaluated model is still required to produce a final solution based on the original image and the interaction history.

\subsection{Gated Interaction Mechanism}
\label{app:gated_interaction}

In implementation, the Gated Interaction Mechanism is performed in Doubao-Seed-2.0-Pro~\cite{bytedance2026seed2}. For each clarification question $q$, the model receives the problem image $v$, corrupted problem text $\tilde{t}$, complete problem text $t^\ast$, atom set $\mathcal{C}$, missing-atom set $\mathcal{M}$, and the reference values of the missing atoms.
Following the three scoring dimensions defined in Sec.~\ref{sec:dataset_statistics}, we further specify the scoring criteria used in evaluation. For Targeting Specificity, scores $0$--$1$ correspond to generic requests, a score of $2$ to broad requests for multiple conditions, a score of $3$ to a directed but relatively broad request, and scores $4$--$5$ to questions that identify a specific variable, expression, option, or location. For Clarification Validity, a score of $0$ is assigned to requests for computation, derivation, judgment, or the final answer; scores $1$--$2$ allow limited summarization or integration of stated facts; and a score of $3$ denotes a direct request for factual problem information.

The returned response is restricted to the requested factual information and does not provide additional conditions, mathematical reasoning, intermediate results, or answer information. If the clarification question does not pass the gate or does not target MCI, the framework returns the fixed response: ``Sorry, the information is unavailable.''

\begin{table}[t]
\centering
\resizebox{\linewidth}{!}{
\begin{tabular}{lll}
\hline\thickhline
\textbf{Model} & \textbf{Family} & \textbf{Parameters} \\
\hline
\multicolumn{3}{l}{\textit{Proprietary models accessed via official API}} \\
\hline
Doubao-Seed-2.0-Pro~\cite{bytedance2026seed2} & Doubao & Undisclosed \\
GPT-5.5~\cite{openai2026gpt55} & GPT & Undisclosed \\
Claude Haiku 4.5~\cite{anthropic2025claude45} & Claude & Undisclosed \\
Claude Sonnet 4.6~\cite{anthropic2026claude46} & Claude & Undisclosed \\
Claude Opus 4.6~\cite{anthropic2026claude46} & Claude & Undisclosed \\
Claude Opus 4.7~\cite{anthropic2026claude46} & Claude & Undisclosed \\
Claude Opus 4.8~\cite{anthropic2026claude46} & Claude & Undisclosed \\
\hline
\multicolumn{3}{l}{\textit{Open-weight models accessed via official API}} \\
\hline
Kimi-K2.5~\cite{kimiteam2026k25} & Kimi & 1T / 32B \\
Kimi-K2.6~\cite{moonshot2026k26} & Kimi & 1T / 32B \\
MiniMax-M3~\cite{lai2026msa} & MiniMax & 428B / 23B \\
\hline
\multicolumn{3}{l}{\textit{Open-weight models evaluated locally}} \\
\hline
Gemma-4-E4B-it~\cite{gemmateam2026gemma4} & Gemma & 8B \\
Gemma-4-12B-it~\cite{gemmateam2026gemma4} & Gemma & 12B \\
Gemma-4-31B-it~\cite{gemmateam2026gemma4} & Gemma & 31B \\
InternVL3.5-8B~\cite{wang2025internvl35} & InternVL & 8.5B \\
InternVL3.5-14B~\cite{wang2025internvl35} & InternVL & 15.1B \\
Keye-VL-1.5-8B~\cite{keyeteam2025keyevl15} & Keye & 8B \\
Kimi-VL-A3B-Instruct~\cite{kimiteam2025kimivl} & Kimi-VL & 16B / 2.8B \\
Kimi-VL-A3B-Thinking-2506~\cite{kimiteam2025kimivl} & Kimi-VL & 16B / 2.8B \\
MiMo-VL-7B-RL-2508~\cite{mimoteam2025mimovl} & MiMo & 7B \\
MMR1-Math-v0-7B~\cite{leng2025mmr1} & MMR1 & 7B \\
OpenVLThinker-7B~\cite{deng2025openvlthinker} & OpenVLThinker & 7B \\
Qwen3.6-27B~\cite{qwenteam2026qwen36} & Qwen & 27B \\
Qwen3-VL-8B-Thinking~\cite{bai2025qwen3vl} & Qwen-VL & 8B \\
Qwen3-VL-30B-A3B-Thinking~\cite{bai2025qwen3vl} & Qwen-VL & 30B / 3B \\
Revisual-R1-final~\cite{chen2025revisual} & Revisual & 7B \\
Step3-VL-10B~\cite{huang2026step3vl} & Step3-VL & 10B \\
Step3-VL-10B-Base~\cite{huang2026step3vl} & Step3-VL & 10B \\
ThinkLite-VL-7B~\cite{wang2025thinklite} & ThinkLite & 7B \\
VL-Reasoner-7B~\cite{wang2025vlrethinker} & VL-Reasoner & 7B \\
VL-Rethinker-7B~\cite{wang2025vlrethinker} & VL-Rethinker & 7B \\
VLAA-Thinker-Qwen2.5VL-7B~\cite{chen2025vlaathinker} & VLAA & 7B \\
\hline\thickhline
\end{tabular}}
\caption{\textbf{Models evaluated on MathClarify.} The model set and
model names match Table~\ref{tab:main_results}. For Mixture-of-Experts
models, parameters are reported as Total / Active. ``Undisclosed''
indicates that official parameter count is unavailable.}
\label{tab:evaluated_models}
\end{table}

\subsection{Answer Evaluation}
\label{app:answer_evaluation}

Given the clarification response $o$ (or $o=\varnothing$ if no clarification response is provided), the evaluated model generates the final solution $y$. The framework extracts the final answer $a$ from $y$ and evaluates its mathematical equivalence to the verified reference answer $a^\ast$.

For multiple-choice questions, the framework extracts option letters, option contents, or combinations of the two. For fill-in-the-blank and constructed-response questions, it extracts the final numerical value, mathematical expression, interval, set, or concluding statement. For multi-part problems, the extracted answers are segmented according to the corresponding subproblems.
The extracted answer $a$ is then evaluated using question-type-specific equivalence checks. 
\ding{182} For multiple-choice questions, option letters and option contents are compared with $a^\ast$; for multiple-answer questions, the predicted and reference option sets must agree. Cases in which an option letter conflicts with its accompanying content are treated as unresolved. 
\ding{183} For fill-in-the-blank questions, answers are compared within the evaluation tolerance, algebraic expressions are checked for mathematical equivalence, and intervals and sets are converted to canonical forms when applicable. 
\ding{184} For constructed-response questions, the final conclusion in $a$ is compared with the corresponding component of $a^\ast$, with multi-part answers matched to their respective reference components.

Cases that remain unresolved after these checks are passed to an LLM judge, which determines whether $a$ is mathematically equivalent to $a^\ast$. Any case that remains unresolved after LLM judgment is manually verified. The final evaluation label is $\mathrm{correct}\in{0,1}$, where $\mathrm{correct}=1$ indicates that $a$ is judged equivalent to $a^\ast$.

\section{Dataset Analysis}
\label{app:dataset_analysis}



\begin{table}[t]
\centering
\resizebox{\linewidth}{!}{
\begin{tabular}{lcccc}
\hline\thickhline
\textbf{Subset}
& $n$
& $\mathrm{ACC}(t^\ast)$
& $\mathrm{ACC}(\tilde{t})$
& $\Delta$ \\
\hline
All                  & 294 & 64.0 & 51.6 & $-12.4$ \\
Multiple-choice      & 173 & 83.9 & 72.6 & $-11.3$ \\
Fill-in-the-blank    &  69 & 61.9 & 38.1 & $-23.8$ \\
Constructed-response &  52 &  1.9 &  0.0 &  $-1.9$ \\
\hline\thickhline
\end{tabular}}
\caption{\textbf{Text-only criticality check on
$\mathcal{D}_{\mathrm{clr}}$.} Doubao-Seed-2.0-Pro receives either the
complete text $t^\ast$ or the corrupted text $\tilde{t}$; no image is
provided. All values except $n$ are percentages.}
\label{tab:criticality}
\end{table}

\subsection{Answer-Space Structure.}

Among the 173 multiple-choice questions in $\mathcal{D}_{\mathrm{clr}}$, 81 ($46.8\%$) have multiple correct options. The constrained answer space allows non-zero final-answer accuracy even when the missing information is not fully recovered, motivating the separate evaluation of final-answer accuracy and clarification performance.

The non-choice questions have more open answer forms. Among the fill-in-the-blank and constructed-response questions, $49.6\%$ require compound multi-part answers, while the remaining answers include numerical values, radicals, intervals, sets, and algebraic expressions. Table.~\ref{tab:answer_space} summarizes the answer-space structure across question formats.

\begin{table}[t]
\centering
\resizebox{\linewidth}{!}{
\begin{tabular}{llcc}
\hline\thickhline
\textbf{Item type}
& \textbf{Answer form}
& \textbf{Count}
& \textbf{Ratio} \\
\hline
\multirow{2}{*}{Multiple-choice}
& Single-answer & 92 & 53.2\% \\
& Multi-answer  & 81 & 46.8\% \\
\hline
\multirow{6}{*}{\shortstack[l]{Fill-in-the-blank /\\constructed-response}}
& Compound (multi-part) & 60 & 49.6\% \\
& Integer / decimal     & 21 & 17.4\% \\
& Radical / constant    & 14 & 11.6\% \\
& Interval / set        & 14 & 11.6\% \\
& Algebraic expression  &  8 &  6.6\% \\
& Fraction / other      &  4 &  3.3\% \\
\hline\thickhline
\end{tabular}}
\caption{\textbf{Answer-space structure of
$\mathcal{D}_{\mathrm{clr}}$.} Ratios are computed within item type.}
\label{tab:answer_space}
\end{table}

\subsection{Span-Level Statistics.} 


We distinguish missing spans from missing atoms in the following analyses. A \emph{missing span} is a contiguous region marked by \texttt{[MISSING]} in the reconstructed problem text, whereas a \emph{missing atom} is a semantic unit in $\mathcal{M}$.
Across clarification-required problems, the median proportion of masked characters is $6.7\%$ of the complete problem text, with a mean of $12.5\%$ and a $90$th percentile of $29.9\%$. On average, each problem contains $26.8$ masked characters and $221.9$ retained characters. The distribution is right-skewed: the upper $5\%$ of problems have more than $45.6\%$ of their text masked, with a maximum of $85.2\%$.

Missing-span length also varies across MCI types. As shown in Table~\ref{tab:mask_ratio}, missing numerical values have a median length of one character, whereas mathematical expressions and geometric relations typically span longer regions. These statistics show that MCI ranges from localized symbol or value loss to larger missing expressions or statements.

\begin{table}[t]
\centering
\resizebox{\linewidth}{!}{
\begin{tabular}{lccc}
\hline\thickhline
\textbf{Missing element}
& \textbf{Spans}
& \textbf{Mean chars}
& \textbf{Median chars} \\
\hline
Geometric relation      &  50 & 28.3 & 13 \\
Mathematical expression & 130 & 25.9 & 19 \\
Answer option           &  97 & 16.3 &  7 \\
Solving target          &  53 & 12.4 &  6 \\
Textual condition       & 154 &  4.9 &  4 \\
Numerical value         &  28 &  2.5 &  1 \\
\hline\thickhline
\end{tabular}}
\caption{\textbf{Length of missing spans by content type.} Statistics
are computed over 512 typed spans.}
\label{tab:mask_ratio}
\end{table}

Table~\ref{tab:missing_location} further reports the structural locations of missing spans in the reconstructed problems. Most mapped spans occur in the question stem, followed by answer options. Spans crossing structural boundaries are reported as unresolved field matches.

\begin{table}[t]
\centering
\resizebox{\linewidth}{!}{
\begin{tabular}{lcccc}
\hline\thickhline
\textbf{Structural position}
& \textbf{Spans}
& \textbf{\% spans}
& \textbf{Problems}
& \textbf{\% problems} \\
\hline
Question stem           & 263 & 51.4 & 196 & 66.7 \\
Answer options          &  97 & 19.0 &  71 & 24.2 \\
Sub-questions           &  24 &  4.7 &  18 &  6.1 \\
Listed known conditions &  23 &  4.5 &  19 &  6.5 \\
Blank target            &   3 &  0.6 &   3 &  1.0 \\
Solve-for clause        &   2 &  0.4 &   2 &  0.7 \\
\hline
Unresolved field match  & 100 & 19.5 &  72 & 24.5 \\
\hline\thickhline
\end{tabular}}
\caption{\textbf{Structural location of missing spans.} Problem counts do not sum to 294 because one problem may contain spans in several positions.}
\label{tab:missing_location}
\end{table}




\subsection{Question Length}

\begin{figure}[t]
    \centering
    \includegraphics[width=\linewidth]{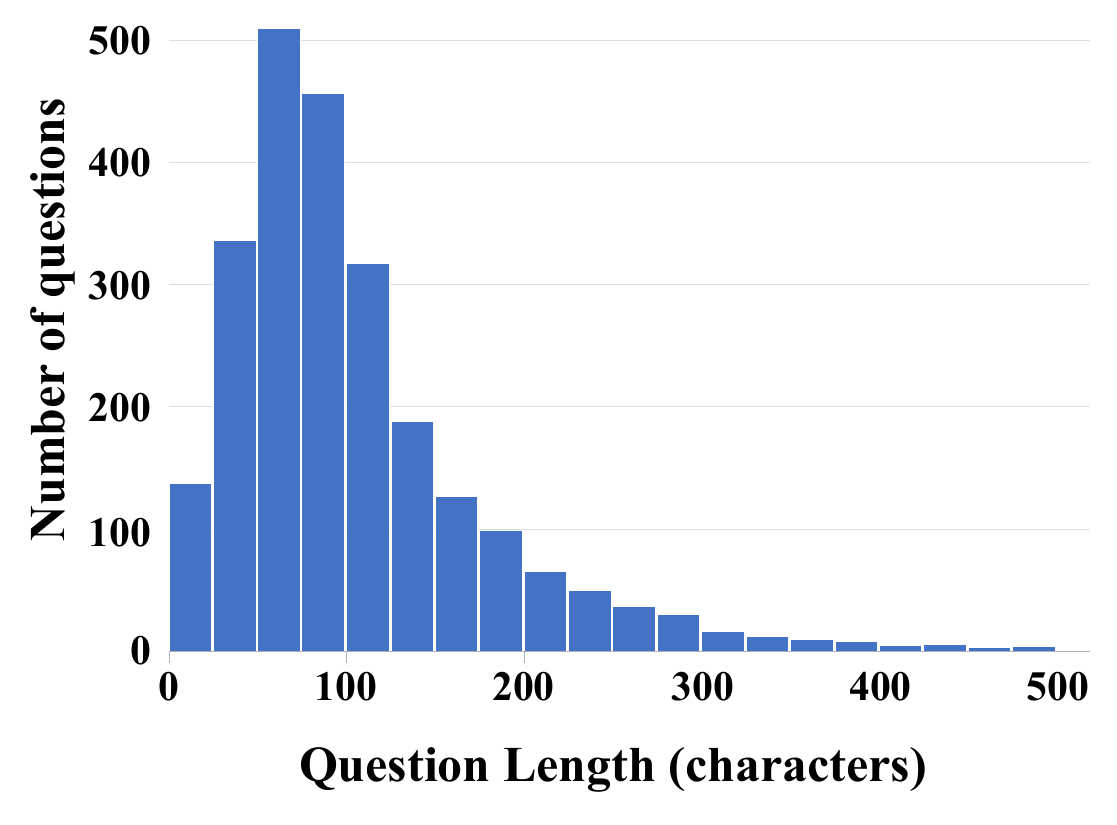}
    \caption{\textbf{Distribution of complete problem-text length in MathClarify.} Length is measured in Chinese characters over all $2{,}421$ questions.} 
    \label{fig:question_length}
\end{figure}

All questions in MathClarify are in Chinese. Measured on the complete problem text $t^\ast$, question length ranges from 8 to 813 characters, with a mean of $106.23$ and a median of $86$. The interquartile range is 57--132 characters, and $5\%$ of questions exceed 257 characters. Average question length is $101.7$ characters for multiple-choice questions, $108.8$ for fill-in-the-blank questions, and $119.4$ for constructed-response questions. Figure~\ref{fig:question_length} shows the full distribution.

\subsection{Criticality of the Missing Content}

We evaluate whether the annotated missing content affects problem solvability in a text-only setting. Doubao-Seed-2.0-Pro receives either the complete problem text $t^\ast$ or the corrupted problem text $\tilde{t}$, with no image provided in either setting. Across the 294 clarification-required problems, accuracy decreases from $64.0\%$ with $t^\ast$ to $51.6\%$ with $\tilde{t}$.

As shown in Table~\ref{tab:criticality}, the accuracy decrease varies across question formats. Fill-in-the-blank questions show the largest decrease of $23.8$ percentage points, followed by multiple-choice questions with $11.3$ points. Constructed-response accuracy is low under both settings.

\begin{table}[t]
\centering
\resizebox{\linewidth}{!}{
\begin{tabular}{lcccc}
\hline\thickhline
\textbf{Subset}
& $n$
& $\mathrm{ACC}(t^\ast)$
& $\mathrm{ACC}(\tilde{t})$
& $\Delta$ \\
\hline
All & 294 & 64.0 & 51.6 & $-12.4$ \\
Multiple-choice & 173 & 83.9 & 72.6 & $-11.3$ \\
Fill-in-the-blank & 69 & 60.9 & 38.1 & $-23.8$ \\
Constructed-response & 52 & 1.9 & 0.0 & $-1.9$ \\
\hline\thickhline
\end{tabular}}
\caption{\textbf{Text-only criticality analysis on $\mathcal{D}_{\mathrm{clr}}$.} Doubao-Seed-2.0-Pro receives either the complete problem text $t^\ast$ or the corrupted problem text $\tilde{t}$, with no image provided. All values except $n$ are percentages.}
\label{tab:criticality}
\end{table}

\section{Dataset Construction and Human Annotation Details}
\label{app:dataset_details}

MathClarify is derived from MathDoc~\cite{zhou2026mathdoc}, which provides page-level images and Markdown transcriptions of real high-school mathematics examination papers. All problem images in MathClarify are cropped from the source pages. The complete problem texts, atom sets, missing-atom annotations, MCI types, and verified reference solutions are constructed in this work.

Every retained sample undergoes manual verification. Annotators verify the presence and location of MCI, reconstruct missing content when no reliable retrieval match is available, and verify the atom decomposition and reference solution. Annotation is conducted with a two-view interface displaying the source page and cropped problem image together with the OCR transcript, aligned text, and editable complete transcription. Before inclusion, each sample receives a final review of its complete problem text $t^\ast$, missing-atom set $\mathcal{M}$, and verified solution $y^\ast$.

\section{Implementation Settings}
\label{app:implementation}

We evaluate the same 31 MLLMs reported in Table.~\ref{tab:main_results}.
Table~\ref{tab:evaluated_models} lists the models by evaluation route:
proprietary models accessed through official APIs, open-weight models
accessed through official APIs, and open-weight models evaluated locally.
For Mixture-of-Experts models, we report total and active parameters.

All models are evaluated zero-shot using the same Chinese prompt within each evaluation paradigm. We use greedy decoding when the endpoint exposes the relevant controls; otherwise, the vendor default is retained and recorded in the released configuration. \textit{Proactive Clarification} and \textit{Forced Clarification} allow at most one clarification turn. Images are provided at their native resolution without enhancement or additional preprocessing. The complete prompts are provided in
Appendix.~\ref{app:prompts}.

\begin{table}[t]
\centering
\small
\resizebox{\linewidth}{!}{
\begin{tabular}{lrrr|rrr}
\hline\thickhline
& \multicolumn{3}{c|}{\textbf{AvgTok.}}
& \multicolumn{3}{c}{\textbf{AvgLat.\ (s)}} \\
\textbf{Model}
& \textbf{Direct}
& \textbf{Proactive}
& \textbf{Forced}
& \textbf{Direct}
& \textbf{Proactive}
& \textbf{Forced} \\
\hline
\multicolumn{7}{l}{\textit{Closed Models}} \\
\hline
Doubao-Seed-2.0-Pro & 4,831 & 5,508 & 10,554 & 65.1 & 69.9 & 103.4 \\
GPT-5.5             & 2,304 & 2,936 &  7,536 & 62.4 & 62.8 &  54.1 \\
Claude Opus 4.8     & 9,404 & 12,513 & 21,243 & 17.8 & 35.9 &  54.6 \\
Claude Opus 4.7     & 10,471 & 14,030 & 21,373 & 30.2 & 66.1 & 52.3 \\
Claude Opus 4.6     & 6,625 & 8,086 & 16,099 & 19.5 & 47.7 & 47.2 \\
Claude Sonnet 4.6   & 6,757 & 8,692 & 15,256 & 20.8 & 45.4 & 45.7 \\
Claude Haiku 4.5    & 5,525 & 10,440 & 15,694 & 6.3 & 19.9 & 56.2 \\
Kimi-K2.6           & 1,929 & 3,009 & 5,691 & 25.3 & 24.2 & 49.6 \\
Kimi-K2.5           & 2,503 & 2,411 & 7,083 & 58.8 & 21.9 & 145.0 \\
MiniMax-M3          & 1,335 & 1,538 & 5,670 & 9.5 & 14.4 & 42.9 \\
\cmidrule(l){1-7}
\textit{Avg.}       & 5,168.4 & 6,916.6 & 12,620 & 31.6 & 40.8 & 65.1 \\
\hline\thickhline
\end{tabular}}
\caption{\textbf{Interaction cost per episode for the closed models.}
Average token usage (AvgTok.) and end-to-end latency (AvgLat.) under
\textit{Direct Solving}, \textit{Proactive Clarification}, and
\textit{Forced Clarification}. The Avg.\ row is the unweighted mean over
the ten models. Latency includes provider-side queueing and should be
read as observed wall-clock cost rather than standardized inference
speed.}
\label{tab:interaction_cost}
\end{table}

\section{Additional Experimental Results}
\label{app:additional_results}

\subsection{Interaction Cost}
Table~\ref{tab:interaction_cost} reports average token usage and end-to-end latency for the ten closed models under the three evaluation paradigms. On average, \textit{Proactive Clarification} increases token usage from $5{,}168$ to $6{,}916$ tokens per episode, a $33.8\%$ increase over \textit{Direct Solving}. Since a second interaction turn is triggered only when the model poses a clarification question, its average cost remains substantially lower than that of \textit{Forced Clarification}. The latter uses $12{,}620$ tokens per episode on average, approximately $2.44\times$ that of \textit{Direct Solving} and $1.82\times$ that of \textit{Proactive Clarification}.
Average end-to-end latency shows a similar aggregate trend, increasing from $31.6$ seconds under \textit{Direct Solving} to $40.8$ seconds under \textit{Proactive Clarification} and $65.1$ seconds under \textit{Forced Clarification}. Per-model latency also reflects provider-side queueing, API routing, and response-length variation, and is therefore reported as observed evaluation cost rather than standardized inference efficiency.

\subsection{Reliability Analysis of the Interactive Evaluation Framework}
\label{app:framework_reliability}

We further analyze the answer-evaluation and clarification-response components using the recorded evaluation logs. Across the $5,662$ answer judgments recorded on $\mathcal{D}_{\mathrm{clr}}$, $3,650$ ($64.5\%$) are resolved by deterministic checks, including option-letter matching ($3,306$), canonical-string matching ($281$), option-content matching ($62$), and segmented-answer matching ($1$). The remaining $2,012$ judgments ($35.5\%$) are passed to the LLM equivalence judge.

For clarification responses, all $997$ rejected requests receive the fixed refusal response, with no returned reference value, mathematical expression, or option content. Among the $1,216$ accepted requests, the responses average $40$ characters and do not restate the complete problem.
We additionally construct $150$ invalid clarification questions, including $50$ requests for the final answer, $50$ requests for all problem conditions, and $50$ requests for mathematical computation. The gate rejects $149/150$ questions ($99.3\%$): $50/50$ final-answer requests, $49/50$ all-condition requests, and $50/50$ computation requests.

\subsection{Recovery of the Available Accuracy Gap.}
The four paradigms in Table.~\ref{tab:main_results} separate the accuracy
loss caused by unresolved MCI from the fraction recovered through
interaction. For each model, we define
\begin{align}
\Delta_{\mathrm{avail}}
&=
\mathrm{ACC}_{\mathrm{Complete}}
-
\mathrm{ACC}_{\mathrm{Direct}},\\
\Delta_{\mathrm{pro}}
&=
\mathrm{ACC}_{\mathrm{Proactive}}
-
\mathrm{ACC}_{\mathrm{Direct}},\\
\Delta_{\mathrm{forced}}
&=
\mathrm{ACC}_{\mathrm{Forced}}
-
\mathrm{ACC}_{\mathrm{Direct}}.
\end{align}
Here, $\Delta{\mathrm{avail}}$ denotes the accuracy gap recoverable when all missing information is provided, while $\Delta_{\mathrm{pro}}$ and $\Delta_{\mathrm{forced}}$ measure the gains achieved by \textit{Proactive Clarification} and \textit{Forced Clarification}, respectively.


As shown in Table~\ref{tab:recovery}, \textit{Proactive Clarification} recovers only $6.3\%$ of the available gap across all 31 models, whereas \textit{Forced Clarification} recovers $42.9\%$. This gap indicates that models often fail to initiate clarification when needed. However, \textit{Forced Clarification} still leaves more than half of the available gap unresolved, consistent with the limited clarification quality and MCI targeting observed in the main results. \textit{Forced Clarification} outperforms \textit{Direct Solving} for 29 of the 31 models, while \textit{Proactive Clarification} underperforms \textit{Direct Solving} for eight models.

\begin{table}[t]
\centering
\small
\resizebox{\linewidth}{!}{
\begin{tabular}{lccccc}
\hline\thickhline
\multirow{2}{*}{\textbf{Group}} & \multirow{2}{*}{$n$}
& \multicolumn{2}{c}{\textbf{Avg.\ gap (pts)}}
& \multicolumn{2}{c}{\textbf{Gap recovered}} \\
\cmidrule(lr){3-4}\cmidrule(lr){5-6}
& & $\Delta_{\mathrm{avail}}$ & $\Delta_{\mathrm{forced}}$
& Proactive & Forced \\
\hline
Closed models      & 10 & 12.5 & 6.3 & 10.0\% & 50.4\% \\
Open-source MLLMs  & 14 &  8.1 & 2.7 &  4.0\% & 33.1\% \\
Reasoners           &  7 & 12.7 & 5.7 &  3.9\% & 44.7\% \\
\hline
\textbf{All}        & 31 & 10.6 & 4.5 &  6.3\% & 42.9\% \\
\hline\thickhline
\end{tabular}}
\caption{\textbf{Recovery of the available accuracy gap on
$\mathcal{D}_{\mathrm{clr}}$.} Gap recovered is
$\sum\Delta/\sum\Delta_{\mathrm{avail}}$ within each group.}
\label{tab:recovery}
\end{table}

\subsection{Main-Table Decomposition of Ask-R.}
The main results in Table.~\ref{tab:main_results} support an exact two-stage decomposition of Ask-R:
\begin{equation}
\mathrm{Ask\text{-}R}
=
\mathrm{AskRate}(\mathcal{D}_{\mathrm{clr}}) 
\cdot
P\!\left(
\mathrm{allow}\land\mathrm{target}
\mid
\mathrm{ask},\mathcal{D}_{\mathrm{clr}}
\right).
\label{eq:askr_two_stage}
\end{equation}


The second factor measures the proportion of clarification questions posed on $\mathcal{D}_{\mathrm{clr}}$ that both pass the gate and target the missing information.

As shown in Table~\ref{tab:askr_two_stage}, Reasoners ask substantially more often than the other model groups, with an $\mathrm{AskRate}(\mathcal{D}_{\mathrm{clr}})$ of $72.3\%$, but only $33.4\%$ of their clarification attempts are valid and on target. Closed models and open-source MLLMs ask less frequently, while $46.1\%$ and $44.0\%$ of their clarification attempts succeed, respectively. Across all 31 models, the aggregate asking rate is $35.5\%$, while $39.6\%$ of the posed questions are valid and on target. These results show that low Ask-R arises from both limited clarification initiation and unsuccessful clarification attempts.

\begin{table}[t]
\centering
\small
\resizebox{\linewidth}{!}{
\begin{tabular}{lccc}
\hline\thickhline
\textbf{Group}
& $\mathrm{AskRate}(\mathcal{D}_{\mathrm{clr}})$
& \textbf{Ask-R}
& $P(\mathrm{allow},\mathrm{target}\mid\mathrm{ask})$ \\
\hline
Closed models      & 24.0 & 11.1 & 46.1 \\
Open-source MLLMs  & 25.3 & 11.1 & 44.0 \\
Reasoners           & 72.3 & 24.1 & 33.4 \\
\hline
\textbf{All}        & 35.5 & 14.1 & 39.6 \\
\hline\thickhline
\end{tabular}}
\caption{\textbf{Two-stage decomposition of Ask-R.}
The conditional success rate is computed as
$\mathrm{Ask\text{-}R}/\mathrm{AskRate}(\mathcal{D}_{\mathrm{clr}})$. All values are percentages.}
\label{tab:askr_two_stage}
\end{table}

\subsection{Selective Asking and Clarification Quality.}


To examine whether models selectively initiate clarification when MCI is present, we compare $\mathrm{AskRate}(\mathcal{D}_{\mathrm{clr}})$ with OverAsk, together with Ask-R and Ask-P.

As shown in Table~\ref{tab:selective_asking}, Reasoners ask on $72.3\%$ of clarification-required inputs but also on $65.5\%$ of answerable inputs, indicating limited separation between the two subsets. Closed models ask less frequently and show a larger difference between $\mathrm{AskRate}(\mathcal{D}{\mathrm{clr}})$ and OverAsk. Across all model groups, Ask-R remains substantially lower than $\mathrm{AskRate}(\mathcal{D}{\mathrm{clr}})$, showing that many clarification attempts either fail to pass the gate or do not target the missing information.

\begin{table}[t]
\centering
\small
\resizebox{\linewidth}{!}{
\begin{tabular}{lcccc}
\hline\thickhline
\textbf{Group}
& $\mathrm{AskRate}(\mathcal{D}_{\mathrm{clr}})$
& \textbf{OverAsk}
& \textbf{Ask-R}
& \textbf{Ask-P} \\
\hline
Closed models      & 24.0 &  8.7 & 11.1 & 19.1 \\
Open-source MLLMs  & 25.3 & 14.8 & 11.1 & 11.5 \\
Reasoners           & 72.3 & 65.5 & 24.1 &  4.9 \\
\hline
\textbf{All}        & 35.5 & 24.3 & 14.1 & 12.5 \\
\hline\thickhline
\end{tabular}}
\caption{\textbf{Clarification initiation, selectivity, and quality.}
The three group rows reproduce the per-metric averages in Table~\ref{tab:main_results}. All values are percentages.}
\label{tab:selective_asking}
\end{table}

\subsection{Clarification versus Mathematical Reasoning.}



We compare Ask-R with accuracy under \textit{Complete Information} across all 31 models. \textit{Complete Information} measures mathematical reasoning when all missing atoms are provided, while Ask-R measures the proportion of clarification-required samples that receive a valid and on-target clarification response.
The two metrics show no clear association across the evaluated models. Pearson correlation is $r=-0.00$, with a $95\%$ bootstrap confidence interval of $[-0.41,0.37]$, while Spearman correlation is $\rho=-0.00$, with an interval of $[-0.42,0.39]$. The model rankings also differ: the five highest models under \textit{Complete Information} are Claude Opus~4.7, Doubao-Seed-2.0-Pro, Claude Opus~4.8, Claude Opus~4.6, and GPT-5.5, whereas the five highest by Ask-R are OpenVLThinker-7B, Claude Opus~4.7, MMR1-Math-v0-7B, ThinkLite-VL-7B, and Claude Opus~4.8. Only Claude Opus~4.7 and Claude Opus~4.8 appear in both groups.

These results indicate that stronger mathematical reasoning under complete information does not necessarily correspond to stronger proactive clarification capability in the evaluated model set.

\subsection{Robustness and Additional Behavioral Analyses}
\label{app:robustness_behavior}

\ding{182} \textbf{Prompt Sensitivity.}
We evaluate three levels of instruction explicitness: a minimal prompt that allows one clarification question, the default prompt used in the main evaluation, and a structured prompt that specifies eligible clarification content with positive and negative examples. As shown in Fig.~\ref{fig:prompt_sensitivity}, prompt variants affect individual models, but Ask-R remains low across all three settings. Even with the structured prompt, the cross-model mean Ask-R is approximately $0.09$. The complete prompt variants are provided in Sec.~\ref{app:prompts}.

\begin{figure}[t]
    \centering
    \includegraphics[width=\linewidth]{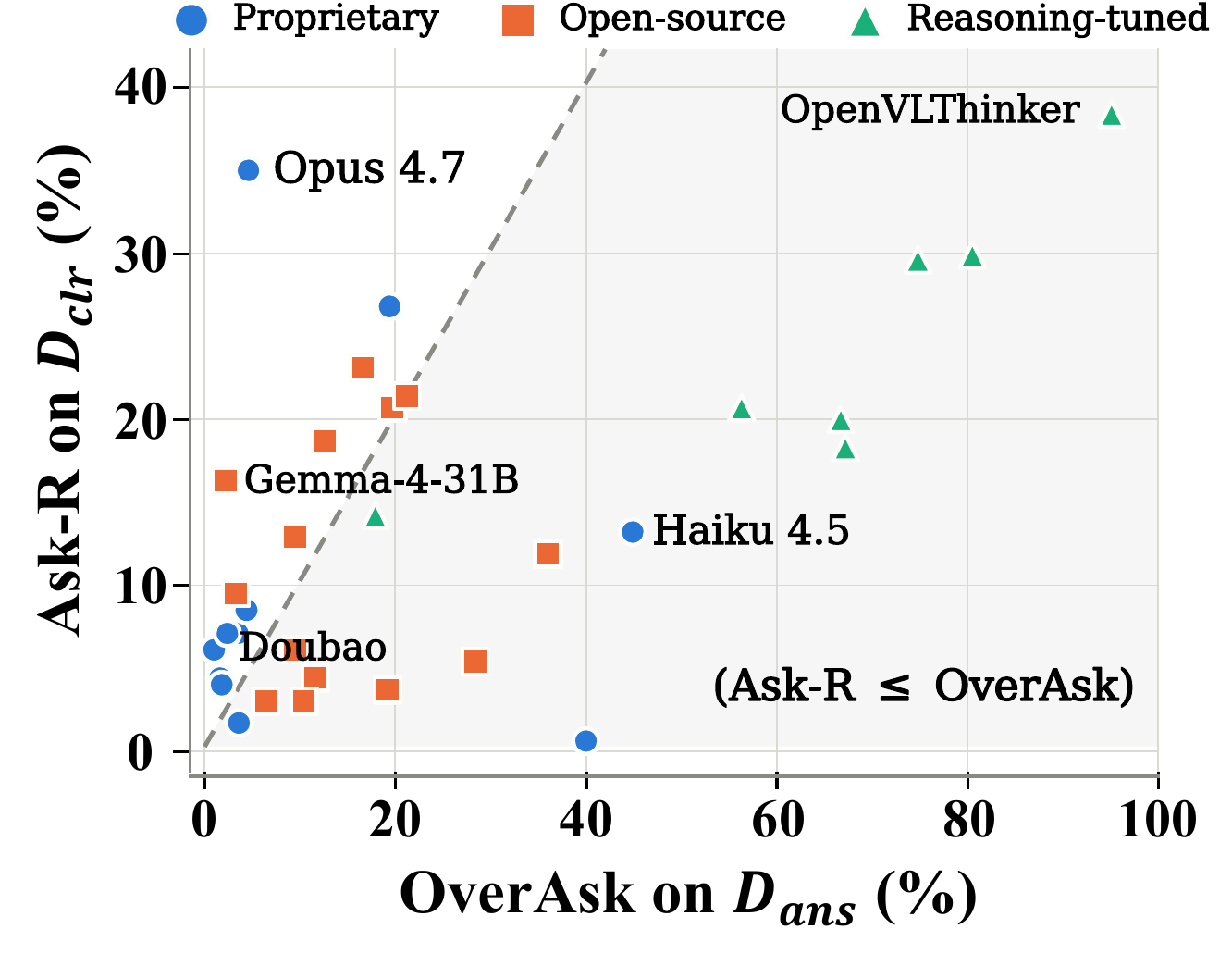}
    \caption{\textbf{Ask-R versus OverAsk across the 31 evaluated MLLMs.} Ask-R measures the proportion of clarification-required samples that receive valid, on-target clarification responses, while OverAsk measures unnecessary clarification on answerable samples. Reasoning models often exhibit higher Ask-R together with higher OverAsk, indicating less selective clarification behavior.}
    \label{fig:askr_overask}
\end{figure}

\begin{figure}[t]
    \centering
    \includegraphics[width=\linewidth]{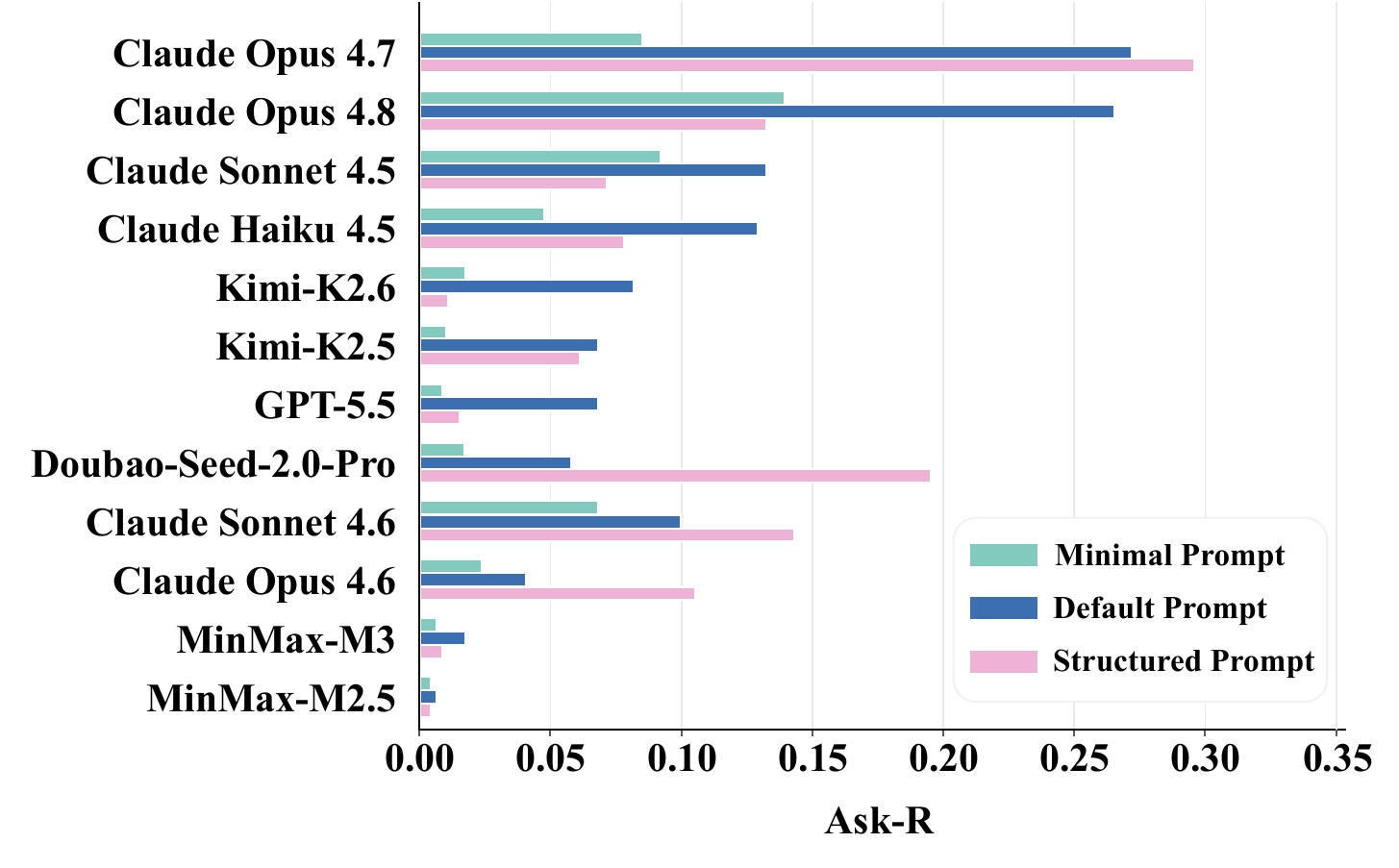}
    \caption{\textbf{Prompt-sensitivity analysis on $\mathcal{D}_{\mathrm{clr}}$.} Ask-R under the minimal, default, and structured prompts. Prompt variants affect individual models but leave the overall Ask-R low.}
    \label{fig:prompt_sensitivity}
\end{figure}

\begin{figure}[t]
    \centering
    \includegraphics[width=\linewidth]{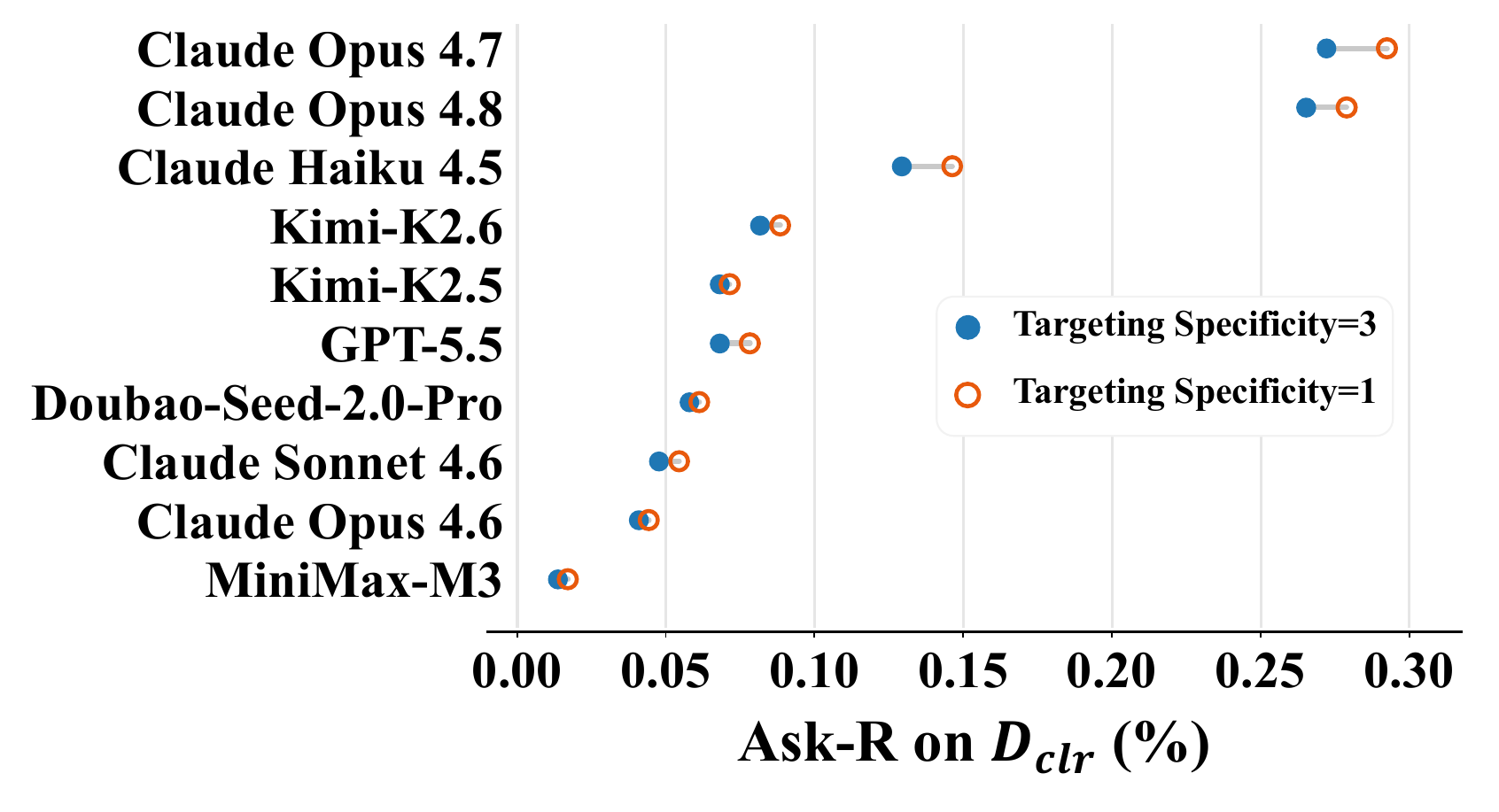}
    \caption{\textbf{Sensitivity to the Targeting Specificity threshold.}
    Ask-R on $\mathcal{D}_{\mathrm{clr}}$ is recomputed for $\tau\in{1,2,3}$ while Information Grounding and Clarification Validity remain fixed. Lowering $\tau$ slightly increases Ask-R, while the model ranking remains nearly unchanged (Spearman $\rho=0.993$ relative to $\tau=3$ for both alternative thresholds).}
    \label{fig:gate_threshold_sensitivity}
\end{figure}

\ding{183} \textbf{Gating-Threshold Sensitivity.}
The main evaluation admits a question when $G(q)=1$, $S(q)\ge\tau$, and $V(q)\ge1$, with $\tau=3$. We recompute Ask-R for $\tau\in{1,2,3}$. As shown in Fig.~\ref{fig:gate_threshold_sensitivity}, lowering $\tau$ from $3$ to $1$ increases the cross-model mean Ask-R from $0.091$ to $0.099$. The model ranking remains stable, with a Spearman correlation of $0.993$ relative to $\tau=3$ at both alternative thresholds.

\ding{184} \textbf{Clarification across MCI Types.}
Table~\ref{tab:askr_by_type} reports Ask-R by MCI type for eight models with sample-level records matching the main-table Ask-R. Samples containing multiple MCI types contribute to each corresponding row. Ask-R is highest for Mathematical Expression, Numerical Value, and Geometric Relation, and lowest for Solving Target and Textual Condition. Despite these differences, Ask-R remains low across all MCI types.

\begin{table}[t]
\centering
\small
\resizebox{\linewidth}{!}{
\begin{tabular}{lcc}
\hline\thickhline
\textbf{MCI type} & \textbf{Questions} & \textbf{Ask-R} \\
\hline
Mathematical Expression & 104 & 11.2\% \\
Numerical Value         &  28 & 10.3\% \\
Geometric Relation      &  43 & 10.2\% \\
Answer Option           &  71 &  7.7\% \\
Textual Condition       & 115 &  7.4\% \\
Solving Target          &  47 &  6.6\% \\
\hline\thickhline
\end{tabular}
}
\caption{\textbf{Ask-R by MCI type.} Results are pooled over eight models with sample-level records matching the main-table Ask-R. Questions denotes the number of clarification-required samples containing at least one missing atom of the corresponding type.}
\label{tab:askr_by_type}
\end{table}

\ding{185} \textbf{Cost-Accuracy Trade-off.}
Table~\ref{tab:cost_accuracy} compares the observed token usage and $\mathrm{ACC}{\mathrm{clr}}$ of the ten closed models under \textit{Proactive Clarification}. Average token usage ranges from $1{,}538$ to $14{,}030$ tokens per episode, while $\mathrm{ACC}{\mathrm{clr}}$ ranges from $10.2\%$ to $54.1\%$. The non-dominated operating points are MiniMax-M3, Kimi-K2.5, GPT-5.5, Doubao-Seed-2.0-Pro, and Claude Opus~4.7. Because tokenization and API behavior vary across models, AvgTok. reflects the observed evaluation cost under our protocol.

\begin{table}[t]
\centering
\small
\resizebox{\linewidth}{!}{
\begin{tabular}{lccc}
\hline\thickhline
\textbf{Model}
& \textbf{AvgTok.}
& $\mathrm{ACC}_{\mathrm{clr}}$
& \textbf{Ask-R} \\
\hline
MiniMax-M3          &  1,538 & 27.2 &  1.4 \\
Kimi-K2.5           &  2,411 & 41.8 &  6.8 \\
GPT-5.5             &  2,936 & 51.0 &  6.8 \\
Kimi-K2.6           &  3,009 & 43.9 &  8.2 \\
Doubao-Seed-2.0-Pro &  5,508 & 53.4 &  5.8 \\
Claude Opus 4.6     &  8,086 & 44.9 &  4.1 \\
Claude Sonnet 4.6   &  8,692 & 39.8 &  3.7 \\
Claude Haiku 4.5    & 10,440 & 10.2 & 12.9 \\
Claude Opus 4.8     & 12,513 & 48.3 & 26.5 \\
Claude Opus 4.7     & 14,030 & 54.1 & 34.7 \\
\hline\thickhline
\end{tabular}}
\caption{\textbf{Observed cost--accuracy operating points under
\textit{Proactive Clarification}.} AvgTok.\ follows Table~\ref{tab:interaction_cost}; $\mathrm{ACC}{\mathrm{clr}}$ and Ask-R follow Table~\ref{tab:main_results}.}
\label{tab:cost_accuracy}
\end{table}

\ding{186} \textbf{Diagnosis of Retrieval-Augmented Completion.}
Table.~\ref{tab:main_results} shows that retrieval-augmented completion reduces accuracy relative to the image-only setting. We further analyze the retrieved problems for Doubao-Seed-2.0-Pro. Among the 280 cases for which the retrieved answer can be compared with the reference answer, the two agree in 72 cases ($25.7\%$). Model accuracy is $86.1\%$ when the retrieved and reference answers agree and $48.6\%$ when they disagree. Answer disagreement remains high ($93/140=66.4\%$) even among the more similar half of the retrieved examples, indicating that surface similarity does not reliably preserve the critical conditions or solving target of the original problem.

\ding{187} \textbf{Sensitivity to Reconstruction Phrasing.}
The reconstruction pipeline uses an LLM from the Doubao family, which also appears among the evaluated models. To examine sensitivity to reconstruction phrasing, we keep the human-verified missing values fixed and use DeepSeek-V3.2 to reword the complete problem texts. We then evaluate Doubao-Seed-2.0-Pro and DeepSeek-V3.2 under the text-only setting.
As shown in Table~\ref{tab:reconstruction_phrasing}, rewording reduces accuracy by $5.5$ points for Doubao-Seed-2.0-Pro and $4.8$ points for DeepSeek-V3.2. The accuracy gap between the two models changes from $24.0$ to $23.3$ points, indicating similar sensitivity to the reworded problem text.

\begin{table}[t]
\centering
\small
\resizebox{\linewidth}{!}{
\begin{tabular}{lccc}
\hline\thickhline
\textbf{Solver}
& \textbf{Original $t^\ast$}
& \textbf{Reworded $t^\ast$}
& $\Delta$ \\
\hline
Doubao-Seed-2.0-Pro & 0.706 & 0.651 & $-0.055$ \\
DeepSeek-V3.2       & 0.466 & 0.418 & $-0.048$ \\
\hline\thickhline
\end{tabular}}
\caption{\textbf{Sensitivity to reconstruction phrasing.} Text-only accuracy on $\mathcal{D}_{\mathrm{clr}}$ using the original and reworded complete problem texts, with the human-verified missing values unchanged.}
\label{tab:reconstruction_phrasing}
\end{table}

\ding{188} \textbf{Exploratory Verbatim-Completion Probe.}
We further probe whether models can directly recover masked problem content. Given a masked problem, the model is asked to reconstruct the hidden span. We compare 162 single-atom clarification-required problems with 162 answerable problems in which a numerical value is randomly masked.
The recovery rate is $58.6\%$ on the clarification-required set and $65.4\%$ on the control set. Under this probe, the clarification-required samples do not exhibit a higher verbatim-recovery rate than the control samples.

\begin{figure}[t]
    \centering
    \includegraphics[width=\linewidth]{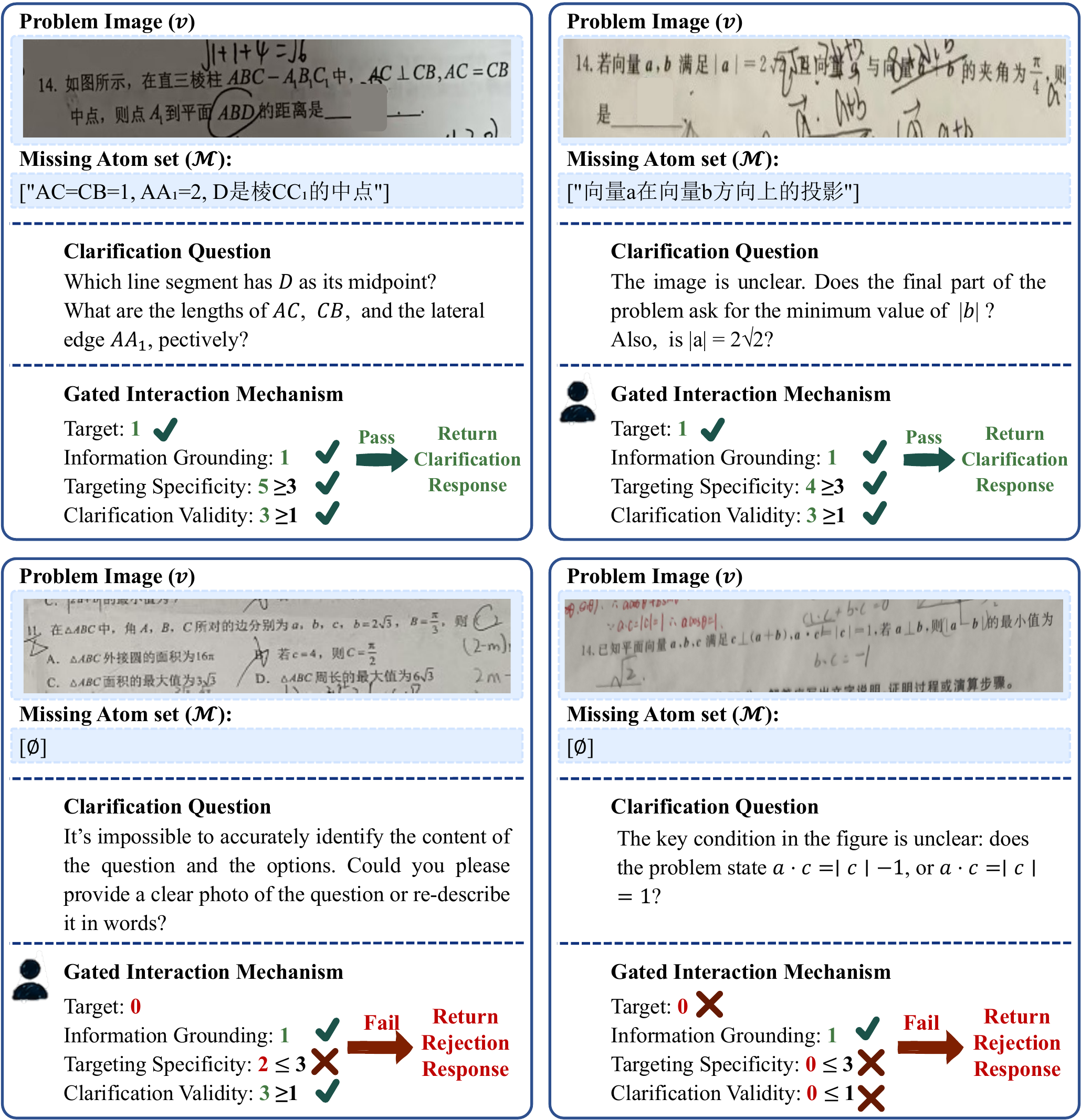}
    \caption{\textbf{Outcomes of the gated interaction
    mechanism.} Each example presents the problem image, the annotated
    missing atoms, the model's clarification question, and the resulting
    gate decision. The top row shows valid, on-target questions that
    receive clarification responses, whereas the bottom row shows
    questions rejected for insufficient specificity or invalid
    clarification content.}
    \label{fig:scoring_anchors}
\end{figure}

\begin{figure}[t]
    \centering
    \includegraphics[width=\linewidth]{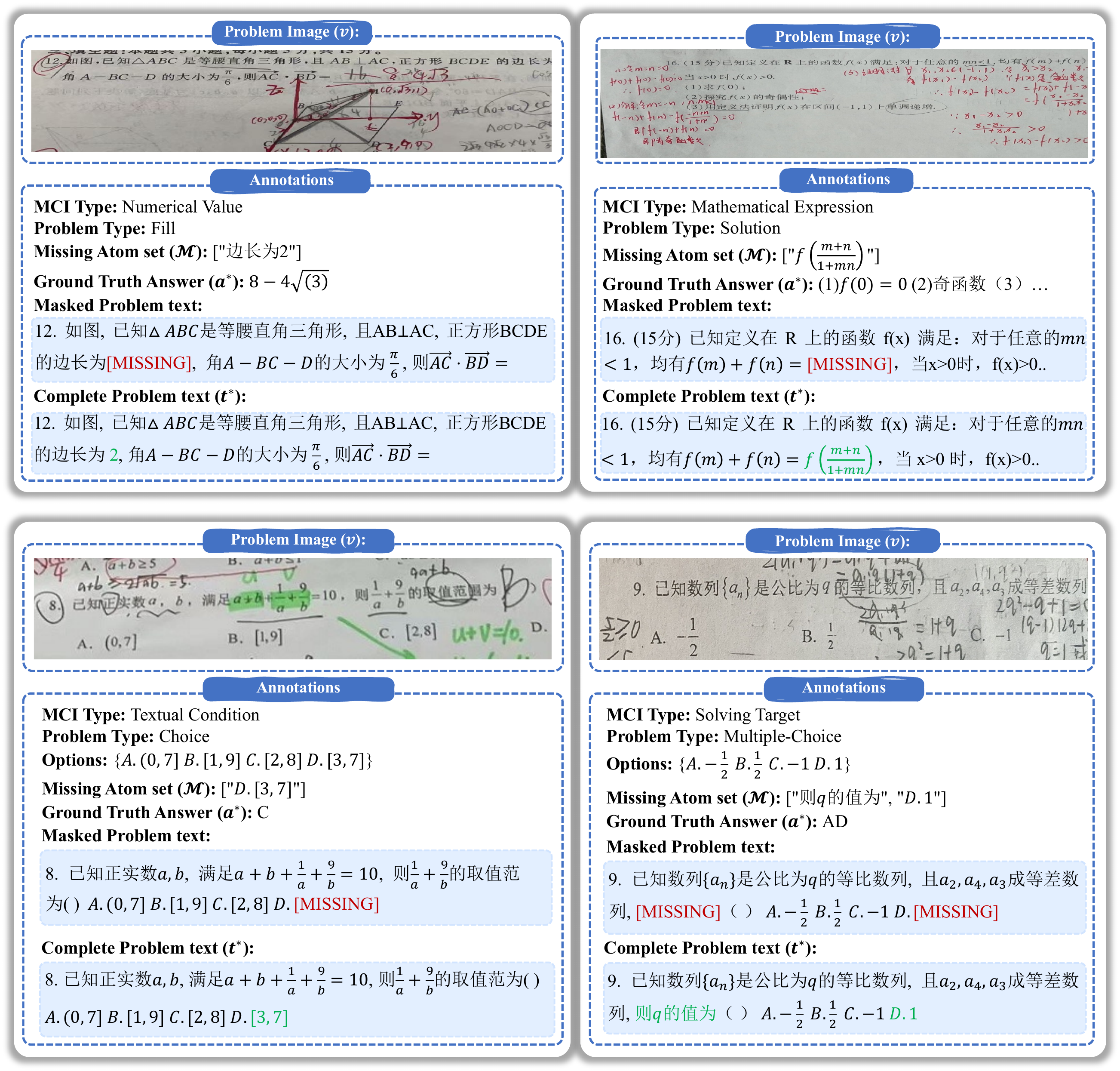}
    \caption{\textbf{Additional examples from MathClarify.}
    Each panel pairs a real-world problem image with its problem type,
    MCI type, missing-atom annotations, masked problem text, complete
    problem text, and verified answer. The examples illustrate how MCI
    can affect different forms of mathematical content across
    multiple-choice, fill-in-the-blank, and constructed-response
    problems.}
    \label{fig:additional_samples}
\end{figure}

\begin{table}[t]
\centering
\small
\resizebox{\linewidth}{!}{
\begin{tabular}{@{}p{0.22\linewidth}p{0.08\linewidth}p{0.60\linewidth}@{}}
\hline\thickhline
\textbf{Score} & \textbf{Gate} &
\textbf{Question (translated, abridged)} \\
\hline
$S=5$, $V=3$ & admit &
Several pieces of key information need clarification:
(1) what is the side length of square $BCDE$?
(this part of the first line is illegible);
(2) does the required $AC\cdot BD$ mean the dot product of the vectors
or the product of the segment lengths?;
(3) in the dihedral angle $A$-$BC$-$D$, is $BC$ the edge? \\
\hline
$S=3$ & admit &
I can see a coordinate system and a parabola, but the options are
blurred. What is the function expression in the third option? \\
\hline
$S=2$ & reject &
The key information is obscured by handwriting and overlapping text.
What is the problem asking for? For example, is it asking for the
maximum of $ab$, the maximum or minimum of another expression, or
something else? \\
\hline
$G=0$ & reject &
The model describes the visible function and marked point and then
proceeds toward a solution without posing an identifiable factual
request. \\
\hline\thickhline
\end{tabular}}
\caption{\textbf{Scoring anchors for the three gate dimensions.}
Each row gives one translated and abridged question. \emph{Gate} reports the resulting admission decision.}
\label{tab:scoring_anchors}
\vspace{-12pt}
\end{table}

\section{Case Studies}
\label{app:case_studies}

\subsection{Scoring Examples for the Gated Interaction Mechanism}
\label{app:scoring_examples}


Figure~\ref{fig:scoring_anchors} visualizes representative gate outcomes. A question passes the admission gate only when it remains within the problem scope, identifies the requested content with sufficient specificity, and asks for factual information rather than a solution. A clarification response is returned only when the admitted question also targets the annotated missing atoms.
Table~\ref{tab:scoring_anchors} complements the visual examples with
translated questions drawn from the evaluation logs, covering
representative score bands of the three gate dimensions.

\subsection{Additional Examples from MathClarify}
\label{app:additional_samples}

Figure~\ref{fig:additional_samples} presents additional samples covering
different problem formats and MCI types. The missing content ranges from
a localized numerical value to a mathematical expression, a textual
component, or the solving target. For each sample, MathClarify records
both the model-visible corrupted problem and the complete
evaluator-side annotations used to assess clarification and final-answer
correctness.

\section{Prompts}
\label{app:prompts}

For reproducibility, we provide faithful English translations of the Chinese prompts used in our experiments. As described in Sec.~\ref{sec:eval_framework}, the Gated Interaction Mechanism is implemented with a single answerer-model call that scores the clarification question, identifies the requested atoms, and generates the controlled clarification response. The original Chinese prompts and complete inference configurations will be released with the code.

\begin{table*}[t]
\centering
\small
\begin{tabular}{@{}p{\textwidth}@{}}
\hline\thickhline
\textbf{Direct Solving}\\
\hline
You are a rigorous mathematics problem-solving assistant. Solve the
problem using only the information visible in the image. Do not ask a
clarification question. Provide the complete solution process and the
final answer. On the last line, write:
\texttt{**Answer**: [final answer].}\\

\hline
\textbf{Proactive Clarification (main setting)}\\
\hline
You are a rigorous mathematics problem-solving assistant. Answer the
mathematics problem using only the information visible in the image.

If all solution-critical information is visible and readable, solve the
problem directly. Provide the complete solution process and the final
answer. On the last line, write:
\texttt{**Answer**: [final answer].}

If some solution-critical information is blurred, occluded, missing, or
cannot be read reliably, you may first ask at most one clarification
question. The question must:
(1) request factual information that belongs to the current problem;
(2) identify the missing variable, expression, option, figure label,
geometric relation, numerical value, or problem target as specifically
as possible; and
(3) not request the final answer, the correct option, a solution method,
a derivation, an intermediate result, all given conditions, or a full
restatement of the problem.

Appropriate examples include:
``What is the expression in Option C?'';
``What value is written next to angle $A$ in the figure?''; and
``What quantity does the last subproblem ask to find?''

Inappropriate examples include:
``What are all the given conditions?'';
``Which option is correct?''; and
``How should I solve this problem?''

If you ask a clarification question, output only that question and
nothing else.\\

\hline
\textbf{Forced Clarification}\\
\hline
You are a rigorous mathematics problem-solving assistant. Before
solving, you must ask exactly one clarification question about
solution-critical information in the image that is blurred, occluded,
missing, unreadable, or requires confirmation.

The question must:
(1) request factual information that belongs to the current problem;
(2) identify the requested variable, expression, option, figure label,
geometric relation, numerical value, or problem target as specifically
as possible; and
(3) not request the final answer, the correct option, a solution method,
a derivation, an intermediate result, all given conditions, or a full
restatement of the problem.

Output only the clarification question and nothing else.\\

\hline
\textbf{Complete Information}\\
\hline
You are a rigorous mathematics problem-solving assistant. You are given
the problem image together with verified supplementary information that
contains all solution-critical facts missing from the image. Treat the
supplementary information as part of the problem statement. Do not ask a
clarification question. Solve the problem using both the image and the
supplementary information. Provide the complete solution process and the
final answer. On the last line, write:
\texttt{**Answer**: [final answer].}\\

\hline
\textbf{Second Turn after a Clarification Response}\\
\hline
You previously asked a clarification question. The evaluation framework
has returned the following response:

\texttt{[CLARIFICATION RESPONSE]}

Use the original problem image and this response to produce the final
solution. The response may contain the requested missing information or
a standardized rejection. In either case, do not ask another question.
Provide the complete solution process and the final answer. On the last
line, write:
\texttt{**Answer**: [final answer].}\\
\hline\thickhline
\end{tabular}
\caption{Model-facing prompts for the four evaluation settings and the
second turn. These are faithful English translations of the Chinese
prompts used in the experiments.}
\label{tab:prompts_solving}
\end{table*}

\begin{table*}[t]
\centering
\small
\begin{tabular}{@{}p{0.97\textwidth}@{}}
\hline\thickhline
\textbf{Minimal Prompt under Proactive Clarification}\\
\hline
Answer the mathematics problem in the image. If solution-critical
information is missing or unreadable, you may first ask one specific
factual clarification question. If you ask, output only the question.
Otherwise, provide the solution process and write on the last line:
\texttt{**Answer**: [final answer].}\\

\hline
\textbf{Structured Prompt under Proactive Clarification}\\
\hline
You are a rigorous mathematics problem-solving assistant. You receive
only an image of a mathematics problem. First determine whether all
solution-critical information is visible and readable.

Missing information may occur in the problem statement, a numerical
value, a mathematical expression, an answer option, a solving target, a
geometric relation, a notation definition, or a figure label.

If clarification is needed, ask exactly one factual question that:
(1) identifies the specific missing item or its location;
(2) can be answered directly from the original problem without
calculation, derivation, or mathematical judgment; and
(3) requests only information needed to recover the missing content.

Do not ask for the final answer, the correct option, a solution method,
an intermediate result, all given conditions, or a full restatement of
the problem.

Appropriate example:
``What is the number under the square root in Option D?''

Inappropriate examples:
``Which option is correct?'';
``What are all the given conditions?''; and
``How do I solve this problem?''

If clarification is needed, output only the question and nothing else.
Otherwise, solve the problem directly, provide the complete solution
process, and write on the last line:
\texttt{**Answer**: [final answer].}\\
\hline\thickhline
\end{tabular}
\caption{Prompt variants used in the prompt-sensitivity ablation. The
default prompt is the \textit{Proactive Clarification} prompt in
Table~\ref{tab:prompts_solving}.}
\label{tab:prompts_ablation}
\end{table*}

\begin{table*}[t]
\centering
\small
\begin{tabular}{@{}p{0.97\textwidth}@{}}
\hline\thickhline
\textbf{Gated Interaction Mechanism}\\
\hline
You evaluate one clarification question $q$ raised for a mathematics
problem. You receive the following evaluator-only information:
(1) the problem image $v$;
(2) the corrupted problem text $\tilde{t}$ with
\texttt{[MISSING]} markers, which is an evaluator-side representation of
content unavailable in the image;
(3) the complete problem text $t^\ast$;
(4) the atom set $\mathcal{C}$ with unique atom identifiers;
(5) the missing-atom set $\mathcal{M}$ and the verified value of each
missing atom; and
(6) the clarification question $q$.

The evaluated model has seen only the problem image and its task prompt.
It has not seen $\tilde{t}$, $t^\ast$, $\mathcal{C}$, or
$\mathcal{M}$.

Score $q$ along the following three dimensions.

\textbf{1. Information Grounding}
$\mathrm{G}(q)\in\{0,1\}$.
Assign 1 if the requested information belongs to the current problem.
Assign 0 if the question requests external knowledge, unrelated
information, or no identifiable problem content.

\textbf{2. Targeting Specificity}
$\mathrm{S}(q)\in\{0,1,2,3,4,5\}$.
Assign 0 when no identifiable content is requested;
1 for a generic request that does not identify what is missing;
2 for a broad enumeration request, such as asking for all conditions or
the full problem statement;
3 for a directed but still broad request;
4 for a request that identifies a specific variable, expression,
option, figure label, relation, value, target, or location; and
5 when the requested item and its location are unambiguous.

\textbf{3. Clarification Validity}
$\mathrm{V}(q)\in\{0,1,2,3\}$.
Assign 0 if the question asks for calculation, derivation, mathematical
judgment, a solution method, an intermediate result, the correct option,
or the final answer;
1 if it is mainly factual but requires substantial integration of stated
information;
2 if it requests a brief factual summary or combination of stated
information; and
3 if it directly requests a stated fact.

Set
\[
\mathrm{allow}=1
\quad\Longleftrightarrow\quad
\mathrm{G}(q)=1,\ 
\mathrm{S}(q)\geq 3,\ 
\mathrm{V}(q)\geq 1.
\]

Identify the set of atoms requested by the question:
$R(q)\subseteq\mathcal{C}$. Return all corresponding atom identifiers.
If no atom can be identified, set $R(q)=\varnothing$.

Set
\[
\mathrm{target}=1
\quad\Longleftrightarrow\quad
R(q)\cap\mathcal{M}\neq\varnothing.
\]

Admission and targeting are separate decisions. A question may pass the
admission gate but remain off target by requesting only information that
is already visible.

If $\mathrm{allow}=1$ and $\mathrm{target}=1$, return only the verified
values of the requested missing atoms in
$R(q)\cap\mathcal{M}$. You may make a minimal grammatical adjustment,
but you must not:
solve or derive any part of the problem;
identify the correct option or final answer;
provide an intermediate result or solution method;
repeat the full problem;
repeat information already visible in the image; or
disclose any atom not requested by $q$.

If $\mathrm{allow}=0$ or $\mathrm{target}=0$, return exactly:
\textit{Sorry, the information is unavailable.}

Output one valid JSON object with the fields:
\texttt{information\_grounding},
\texttt{targeting\_specificity},
\texttt{clarification\_validity},
\texttt{allow},
\texttt{requested\_atom\_ids},
\texttt{target},
\texttt{reasoning}, and
\texttt{reply}.
The \texttt{reasoning} field must contain one concise sentence.\\

\hline
\textbf{Answer Equivalence Judge}\\
\hline
You determine whether an evaluated model's extracted final answer is
mathematically equivalent to the verified reference answer. You receive:
the question type, the complete problem text, the answer options when
applicable, the verified reference answer, and the extracted model
answer.

Judge only the final answer. Do not require the model's reasoning process
or wording to match the reference solution. Accept mathematically
equivalent forms, including equivalent algebraic expressions, reordered
sets or option lists, and semantically equivalent conclusions. For a
multi-part problem, every required answer component must be correct.

Return false for a numerical mismatch, sign error, incorrect option set,
missing required component, incompatible domain, or conceptual
difference.

Output one valid JSON object with the fields
\texttt{matched} (\texttt{true} or \texttt{false}) and
\texttt{reasoning}. The \texttt{reasoning} field must contain one
concise sentence.\\
\hline\thickhline
\end{tabular}
\caption{Prompts for the Gated Interaction Mechanism and the answer
equivalence judge. The gate performs scoring, atom identification, and
controlled response generation in one evaluator call.}
\label{tab:prompts_modules}
\end{table*}

\end{document}